\documentclass[pdflatex,sn-basic,Numbered]{sn-jnl}
\usepackage{graphicx}
\usepackage{amsmath,amssymb,amsfonts}
\usepackage{array,booktabs,multirow}
\usepackage{adjustbox}
\usepackage[section]{placeins}
\usepackage{xcolor}
\usepackage{textcomp}
\usepackage{url}
\providecommand{\doi}[1]{\url{https://doi.org/#1}}
\begin{document}
\title[UMT-DD for nighttime depth estimation]{UMT-DD: Reliability-Guided Heterogeneous Teacher Distillation for Nighttime Monocular Depth Estimation}
\author[1]{\fnm{Mohan} \sur{Zhang}}\email{202400130129@mail.sdu.edu.cn}
\author[1]{\fnm{Xuetai} \sur{Wang}}\email{202500120007@mail.sdu.edu.cn}
\author[1]{\fnm{Jiayan} \sur{Jiang}}\email{202400120071@mail.sdu.edu.cn}
\author*[1]{\fnm{Ming} \sur{Fang}}\email{fangming@sdu.edu.cn}
\author*[1]{\fnm{Baiyang} \sur{Wang}}\email{202320482@mail.sdu.edu.cn}
\affil[1]{\orgname{Shandong University}, \orgaddress{\city{Jinan}, \country{China}}}
\abstract{\textbf{Purpose:} Nighttime monocular depth estimation is affected by weak texture, glare, reflections, and errors in teacher-generated supervision. \par\textbf{Methods:} We present UMT-DD, a framework that combines heterogeneous teacher distillation, early-feature illumination adaptation, and training-time reference-frame constraints. Teacher confidence proxies, prediction validity, and disagreement select among fused inverse depth, local ordinal supervision, anchor-teacher supervision, and reduced supervision. A Relative Illumination Geometry Adapter (RIGA) incorporates illumination differencing and neighborhood affinity into the early stages of a compact student. Reference-frame geometry and a daytime depth-distribution prior provide additional training constraints, while the deployed predictor retains a single-frame architecture. \par\textbf{Results:} On nuScenes-Night, UMT-DD achieves an AbsRel of 0.1884, compared with 0.1921 for md4all, with 14.431M active parameters. The quantitative comparison also includes 2026 baselines evaluated under the same settings. Single-frame FP32 inference takes 9.56 ms on a Tesla V100, compared with 5.45 ms for md4all. On Oxford RobotCar nighttime scenes, the model obtains 0.0854 AbsRel, 2.4128 RMSE, and 0.9027 $\delta_1$. A controlled embedded experiment with road-reference scale alignment yields a mean absolute trigger-distance error of 0.032 m over 40 trials at a 0.5-m threshold. \par\textbf{Conclusion:} These results characterize the accuracy and runtime of the complete framework and its use in a calibrated local distance-triggering task.}
\keywords{Monocular depth estimation, nighttime perception, knowledge distillation, illumination adaptation, embedded vision}
\maketitle
{\small\noindent Ming Fang and Baiyang Wang are co-corresponding authors.\\
ORCID: Ming Fang, \href{https://orcid.org/0009-0009-2707-7108}{0009-0009-2707-7108}; Baiyang Wang, \href{https://orcid.org/0000-0002-4418-0715}{0000-0002-4418-0715}.\par}

\section{Introduction}

Nighttime monocular depth estimation is relevant to low-cost perception for mobile robots and vehicles, where a single camera must operate under illumination and weather changes. Depth predictions support scene layout analysis and obstacle localization, but weak texture, glare, and wet-road reflections can corrupt both the input features and the supervision used to train a depth estimator \cite{wang2021rnw,gasperini2023md4all}. A reliable training signal is therefore difficult to obtain precisely where the image evidence is least informative.

\begin{figure}[!htbp]
\centering
\includegraphics[width=\linewidth]{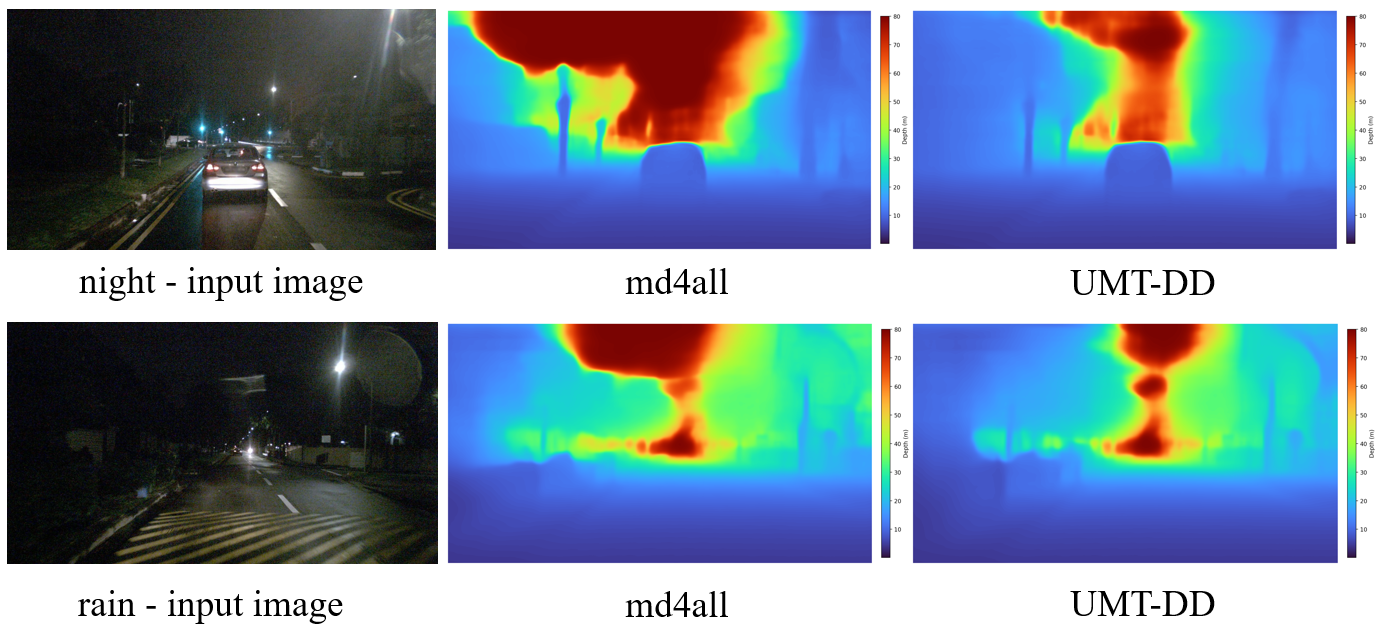}
\caption{Selected nighttime depth predictions. Differences near distant structures, light sources, and reflective roads illustrate the challenges addressed by teacher supervision and shallow-feature adaptation.}
\label{fig:intro_visual}
\end{figure}

Adverse-condition depth methods use appearance translation, domain adaptation, illumination modeling, or pretrained geometry models \cite{wang2021rnw,gasperini2023md4all,yang2024ddc,zeng2025depthdark,yang2026pema}. Recent 2026 methods further investigate CNN--Transformer feature interaction in DIDAF-Depth \cite{chen2026didaf} and illumination-adaptive image enhancement in IAIE\_LDE \cite{cao2026iaielde}. Teacher distillation transfers useful structure without requiring new target-domain depth annotations. It also transfers errors: teachers can fail together, confidence values may be uncalibrated, and predictions in different depth conventions cannot be averaged directly. ACDepth combines teacher distillation and ordinal guidance for adverse conditions \cite{jiang2025acdepth}, motivating further investigation of how heterogeneous teacher predictions should be selected when they conflict.

UMT-DD studies a more specific design choice: selecting the form of supervision from heterogeneous teachers using confidence proxies, validity, and disagreement. A relative-depth teacher and a metric-depth teacher supplement an md4all anchor. The student uses fused inverse depth in low-disagreement regions and local order or anchor supervision elsewhere. The selection estimates supervision suitability from available teacher evidence. Agreement is treated as a routing cue because mutually consistent predictions can still be inaccurate.

We also adapt illumination-differencing operations from LDCNet \cite{yan2024ldc} into an early-feature residual adapter, RIGA. Its role is to modify the representation presented to the decoder under nonuniform lighting. Building on differencing responses and illumination-dependent neighborhood centers, RIGA combines relative-response affinity with residual adaptation in the early encoder stages.

Finally, the training pipeline incorporates motion and structure priors related to Syn2Real-Depth \cite{yan2025syn2real}. We distinguish this inherited adaptation procedure from the teacher-routing design. At inference, the model retains image normalization, a ResNet-18 encoder with two adapters, and a depth decoder. Training-only teachers, reliability prediction, pose estimation, and reference matching are removed. Condition-dependent image normalization uses a day/night condition label in addition to the RGB frame.

The benchmark results show a Night AbsRel reduction from 0.1921 to 0.1884 relative to md4all. They also show a runtime cost: latency rises from 5.45 to 9.56 ms on the reported V100 setup. A robot demonstration evaluates a local, calibrated distance-triggering task at 0.5 m. This motivates embedded use, but does not establish vehicle-scale ranging, braking performance, or robustness to changes in camera pose.

The work makes the following contributions.
\begin{itemize}
\item A heterogeneous-teacher supervision design that selects among fused inverse depth, ordinal relations, anchor supervision, and reduced supervision using confidence and disagreement cues.
\item An early-feature adapter that extends illumination-differencing operations with relative-response neighborhood affinity and bounded residual coefficients in a compact monocular student.
\item An evaluation of nighttime depth accuracy, single-frame inference cost, and a controlled embedded distance-triggering pipeline with road-reference scale alignment.
\end{itemize}

\begin{figure}[!htbp]
\centering
\includegraphics[width=\linewidth]{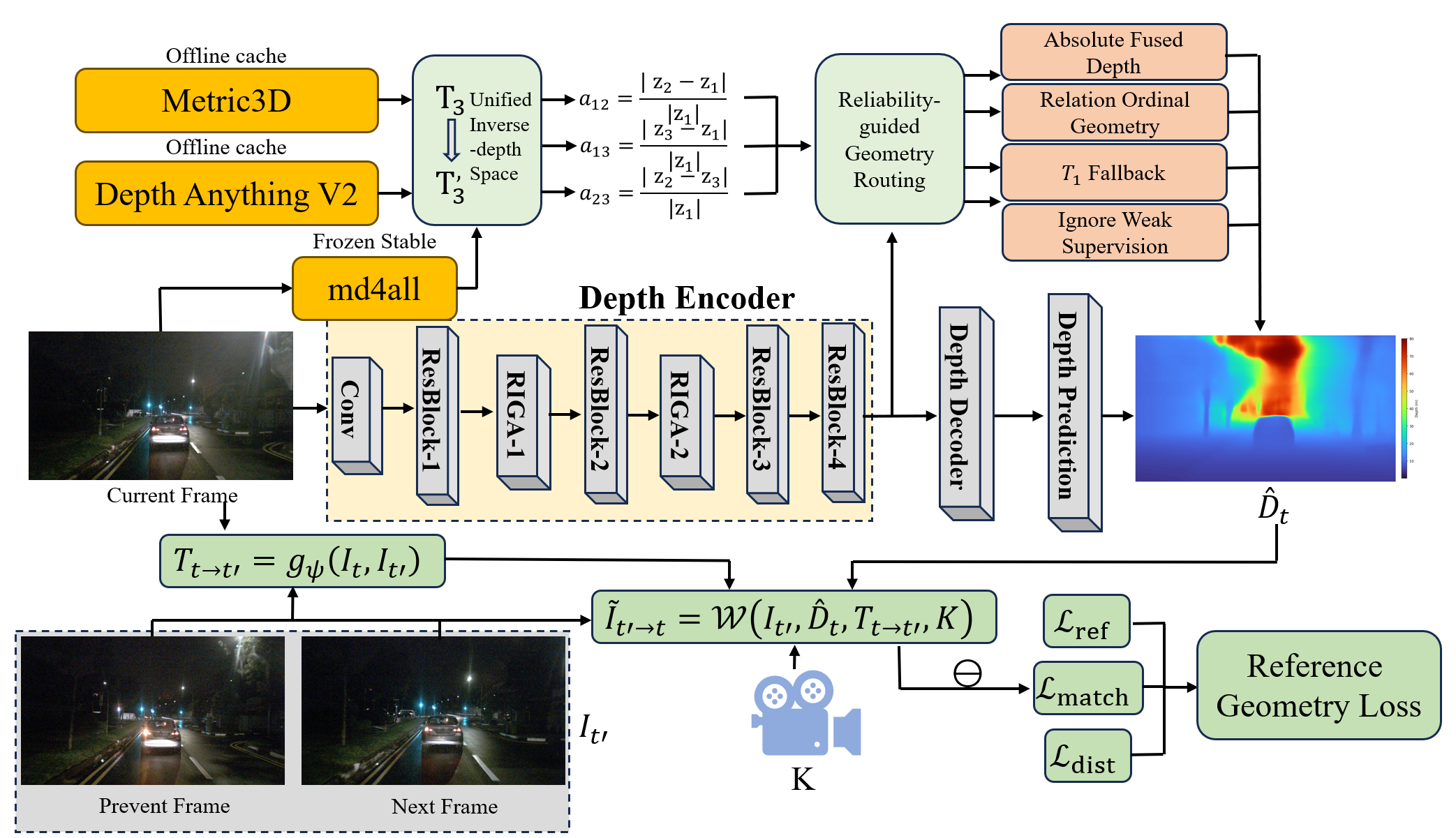}
\caption{Overview of UMT-DD. During training, predictions from heterogeneous teachers are weighted using confidence and disagreement cues and constrained using reference-frame evidence. RIGA modules adapt early encoder features to local illumination changes. The teacher networks, reference frames, pose-estimation network, and supervision-category targets are not used during inference.}
\label{fig:overall_architecture}
\end{figure}

\section{Related Work}

\subsection{Monocular Depth Estimation}

Monocular depth estimation recovers scene geometry from a single RGB image. Since depth cannot be uniquely determined from image appearance alone, early deep networks were trained with depth measurements collected by LiDAR or RGB-D sensors \cite{eigen2014depth,laina2016deeper}. Later methods improved supervised depth estimation through stronger encoder--decoder architectures, ordinal regression, local planar guidance, and adaptive depth bins \cite{bhat2021adabins}. Although these methods perform well on standard benchmarks, collecting dense depth annotations remains expensive. Moreover, depth measurements projected from range sensors are usually sparse in the image domain and may contain noise in adverse conditions.

Self-supervised methods avoid the need for dense ground-truth depth by using stereo pairs or monocular video as the training source \cite{garg2016unsupervised,godard2017unsupervised,zhou2017sfmlearner,godard2019monodepth2}. In the monocular-video setting, a depth network and a pose network are commonly trained together by reconstructing a target image from neighboring frames. This approach has become an important alternative to sensor-supervised training, but it relies on sufficiently stable image correspondence. At night, exposure changes, reflections, and weak textures can make photometric reconstruction unreliable. Sensor supervision and self-supervision therefore suffer from different problems in degraded scenes, which makes it useful to draw geometric information from more than one source.

\subsection{Depth Estimation under Nighttime and Adverse Conditions}

Nighttime images differ from daytime images in more than overall brightness. Headlights and streetlights produce strong local contrast, wet roads introduce reflections, and dark regions often contain little texture and considerable image noise. These effects alter both the image features used for depth prediction and the frame-to-frame correspondence used during training. Errors are therefore common in dark areas, on reflective roads, around object boundaries, and in distant regions.

Previous work has addressed these difficulties using domain adaptation, image translation, illumination regularization, modified photometric losses, additional sensors, synthetic adverse-condition data, and pretrained depth models \cite{wang2021rnw,gasperini2021r4dyn,gasperini2023md4all,yang2024ddc,tosi2024diffusion,zeng2025depthdark,yang2026pema}. RNW and data distribution compensation reduce the effect of the daytime--nighttime appearance gap. In a different direction, md4all trains a model to process adverse-condition images using supervision obtained under standard conditions. More recent methods adapt large pretrained depth models or multimodal representations to low-light and adverse scenes. These approaches have improved nighttime depth estimation considerably, but reliable training geometry is still difficult to obtain. An image may look clearer after enhancement without providing more accurate geometric cues, and a strong pretrained model can still produce incorrect depth in heavily degraded regions.

Recent 2026 studies address nighttime depth estimation through architectural fusion and illumination correction. DIDAF-Depth \cite{chen2026didaf} combines a CNN--Transformer interaction encoder, dual-attention feature fusion, and edge-aware multiscale reconstruction to integrate local structure with global context. IAIE\_LDE \cite{cao2026iaielde} uses an S-shaped illumination-adaptive correction model followed by low-light image enhancement and depth estimation to mitigate inconsistent illumination. These approaches primarily improve feature extraction or input appearance. UMT-DD instead emphasizes the selection of geometric supervision from heterogeneous teachers, together with shallow-feature adaptation and training-time reference constraints. We evaluate both recent methods under the same nuScenes evaluation settings as UMT-DD to examine this distinction quantitatively.

LDCNet introduces recurrent inter-convolution differencing (RICD) and illumination-affinitive intra-convolution differencing (IAICD) \cite{yan2024ldc}. RICD compares responses from different convolution kernels; IAICD builds an adaptive center using neighboring features and estimated illumination. RIGA builds directly on these two operations. Our adaptation uses depthwise differencing in shallow encoder features, removes a local trend from the learned response, and combines affinity aggregation with a bounded residual update. The resulting module adapts the differencing-center framework to shallow monocular features while retaining a residual connection to the pretrained encoder representation.

Syn2Real-Depth \cite{yan2025syn2real} transfers motion and cost-volume information through daytime, synthetic-adverse, and real-adverse training stages, and regularizes a depth-distribution prior. UMT-DD uses this line of adaptation as a training component. Cost-volume learning, synthetic-to-real adaptation, and the distribution prior are not claimed as new mechanisms. This adaptation supplies complementary motion and distribution constraints to the supervision-selection stage.

\subsection{Vision-Based Depth and Distance Measurement}

Vision-based systems can serve as noncontact measuring instruments when images acquired by a camera are processed to estimate a physical quantity rather than only to recognize visual content \cite{shirmohammadi2014camera}. For monocular depth estimation, the network output forms one part of a broader measurement chain that also includes image acquisition, camera calibration, scale determination, target localization, and distance extraction. Camera intrinsics, lens distortion, mounting pose, and illumination can therefore influence the final distance result. Established camera-calibration studies have accordingly emphasized evaluating calibration accuracy rather than considering calibration only as an implementation step \cite{salvi2002calibration}. Recent studies in the \emph{IEEE Transactions on Instrumentation and Measurement} have further investigated real-time monocular depth estimation on edge devices \cite{liu2023realtime} and self-supervised monocular depth estimation with depth--motion priors for pseudo-LiDAR generation \cite{yuan2025depthmotion}. These works demonstrate the growing role of monocular depth estimation in efficient and learning-based measurement systems.

The International Vocabulary of Metrology defines a measurement result as the set of quantity values attributed to a measurand together with relevant information \cite{jcgm200vim}, while the Guide to the Expression of Uncertainty in Measurement provides the general framework for evaluating and combining uncertainty contributions \cite{jcgm100gum}. In learning-based vision systems, relevant contributions may arise from the camera and its calibration, environmental conditions, scale alignment, target localization, and the depth-estimation algorithm itself. These considerations are particularly important at night because illumination, glare, and reflection directly perturb the acquired image before errors propagate through the remaining processing chain.

Existing nighttime monocular-depth methods primarily evaluate image-domain depth errors and cross-domain robustness. In this work, these evaluations are retained, while the trained model is additionally integrated into an embedded distance-triggering system. The physical-platform experiment treats the model output as an intermediate depth quantity, applies road-reference scale alignment, and evaluates the resulting obstacle-distance cue against an independently measured reference distance. This system-level evaluation connects the proposed nighttime depth method to a concrete vision-based measurement task without changing the single-frame inference architecture.

\subsection{Teacher-Guided Depth Learning}

Depth Anything V2 learns transferable relative-depth representations \cite{yang2024dav2}, while Metric3D learns metric geometry through canonical-camera modeling \cite{yin2023metric3d}. Their outputs differ in scale and interpretation, so the exact teacher variant and preprocessing determine whether their predictions are compatible with the anchor teacher. Foundation teachers may incorporate depth supervision during pretraining even when the student receives no ground-truth depth on the target training set.

ACDepth combines adverse-weather data generation and knowledge distillation, including ordinal guidance \cite{jiang2025acdepth}. UMT-DD differs in its explicit use of three teacher sources and four supervision categories controlled by validity and disagreement. The methodological distinction lies in selecting the supervision category from heterogeneous teacher evidence, complementing the depth and ordinal guidance used in prior distillation approaches.

\section{Method}

\subsection{Framework}

UMT-DD is designed to train a compact monocular depth model for night and adverse scenes. At inference time, the depth predictor takes one RGB image $I_t$ as input after the prescribed normalization and predicts an inverse depth map
\begin{equation}
\hat{z}_t=f_\theta(I_t),
\end{equation}
where $z$ denotes inverse depth. The reciprocal gives depth in the scale inherited from the student training convention. A metric teacher does not by itself guarantee that the final prediction is metrically calibrated on a new camera; the embedded experiment applies a separate road-reference scale alignment.

The student network follows a common encoder-decoder design. We use a ResNet-18 encoder \cite{he2016resnet} and a skip-connected depth decoder. The decoder predicts multi-scale sigmoid disparities, which are mapped to an inverse-depth range determined by the minimum and maximum depth. We keep this inference structure simple on purpose. The main difficulty is moved to the training stage, where unreliable nighttime supervision and corrupted low-level features are handled explicitly.

The training pipeline contains two main components. The first is reliability-guided geometry filtering, which builds supervision from heterogeneous teachers and verifies it with reference-frame evidence. The second is relative-illumination feature adaptation, which reduces feature disturbances caused by glare, reflections, and low-light noise in the early encoder stages. Teacher selection and reference constraints are training-only operations. Image normalization, the encoder, RIGA, and the decoder remain active during inference.

The overall structure is shown in Fig.~\ref{fig:overall_architecture}. The key design is to move reliability reasoning to the training stage, while keeping the deployed model as a compact single-frame depth estimator.

\subsection{Reliability-Guided Geometry Filtering}

The first problem in nighttime depth learning is not the lack of supervision alone, but the uncertainty of the supervision itself. In clear scenes, a teacher prediction can often be used as a reasonable pseudo label. In night scenes, this assumption becomes weaker. A teacher may fail in dark regions, another may be affected by reflective roads, and different teachers may disagree on distant objects. Directly averaging them would hide this conflict rather than solve it.

UMT-DD therefore uses a reliability-guided filtering strategy. The purpose is not simply to choose one teacher from several candidates. Instead, the model decides which form of knowledge should be learned at each pixel: fused inverse depth, ordinal relation, stable-teacher fallback, or weakened supervision.

\begin{figure}[!htbp]
\centering
\includegraphics[width=\linewidth]{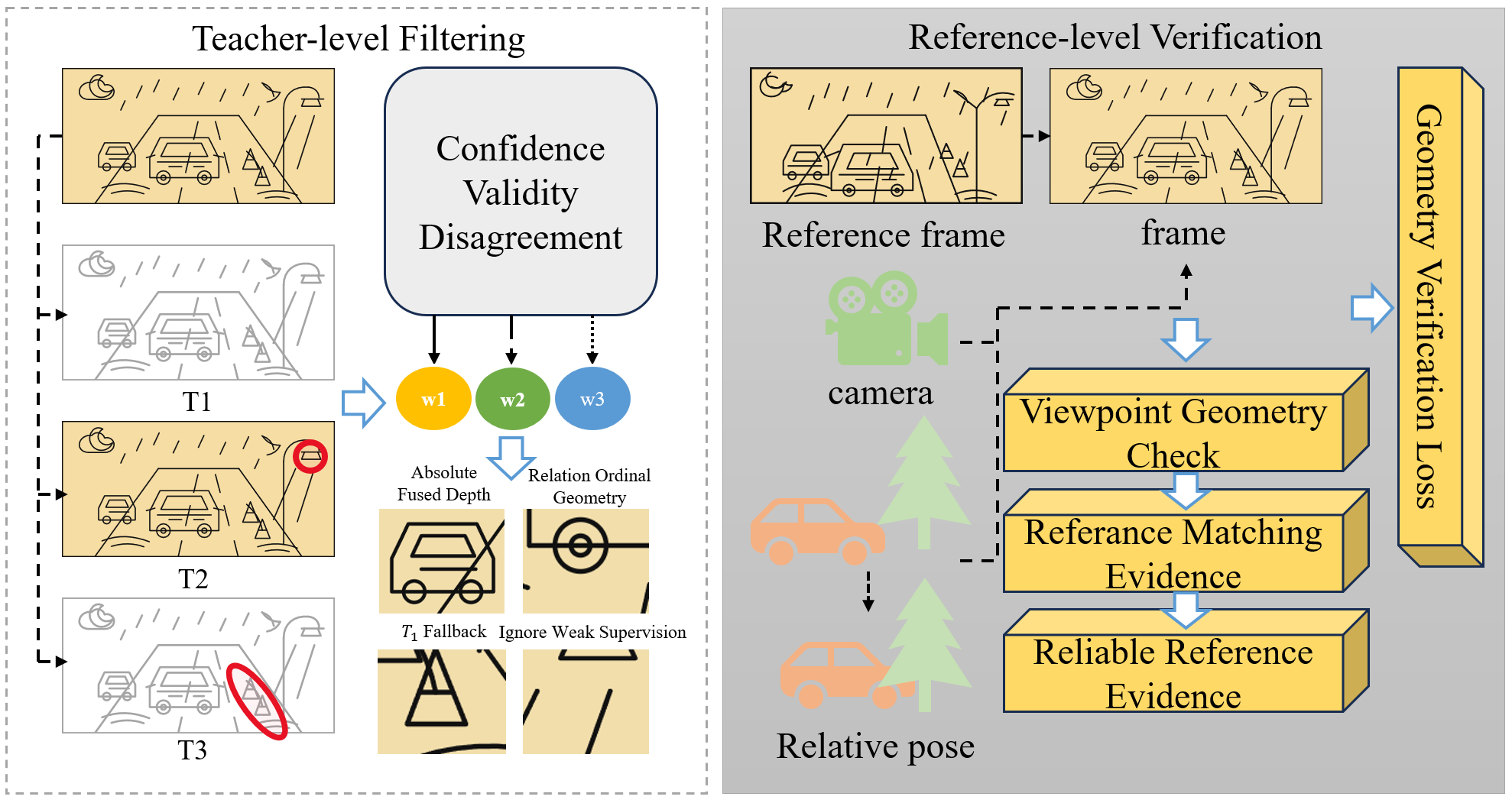}
\caption{Reliability-oriented information selection in UMT-DD. Teacher-level filtering selects useful supervision according to teacher confidence, validity, and cross-teacher disagreement. Training-time reference constraints add neighboring-frame evidence; consistency does not certify correctness.}
\label{fig:reliability_framework}
\end{figure}

Fig.~\ref{fig:reliability_framework} illustrates this reliability selection process. Teacher-level filtering first selects useful supervision from heterogeneous teacher predictions, and reference-level verification then checks whether the selected geometry is supported by neighboring-frame evidence during training. This design is especially useful around distant sky-scene boundaries, where different teachers may give inconsistent far-range geometry under weak visual evidence.

\subsubsection{Heterogeneous Teacher Sources}

We use three complementary teacher sources. The first teacher $T_1$ is the frozen official md4all depth network \cite{gasperini2023md4all}. It is implemented as a frozen depth network and produces inverse depth at multiple scales. The second teacher $T_2$ is Depth Anything V2 \cite{yang2024dav2}, used for relative inverse depth. The third teacher $T_3$ belongs to the Metric3D family \cite{yin2023metric3d}, used for metric depth before conversion to inverse depth. Cached confidence proxies accompany $T_2$ and $T_3$; these maps must not be interpreted as calibrated probabilities of correctness or assumed to be native outputs of either model. In implementation, $T_2$ and $T_3$ are loaded from an offline teacher cache, while $T_1$ is evaluated online inside the training loss.

The three teachers do not provide the same type of information. $T_1$ serves as a stable anchor, $T_2$ is useful for relative scene structure, and $T_3$ provides metric geometry when its confidence is high. However, the difference among them also makes direct fusion unsafe. UMT-DD first brings them into a common inverse-depth space and then measures their disagreement before constructing the final supervision.

Let the inverse-depth prediction from $T_1$ be $Z_1$. For $T_3$, the metric depth $D_3$ is clamped to a valid range and converted to inverse depth:
\begin{equation}
Z_3=\frac{1}{\operatorname{clip}(D_3,d_{\min},d_{\max})}.
\end{equation}
For $T_2$, the output is relative inverse depth and does not have a fixed global scale or offset. We align it to the stable teacher $T_1$ with a robust median and MAD transformation:
\begin{equation}
Z_2^{a}
=
\frac{Z_2-\operatorname{med}(Z_2)}
{\operatorname{MAD}(Z_2)+\epsilon}
\operatorname{MAD}(Z_1)
+
\operatorname{med}(Z_1),
\end{equation}
where $\operatorname{med}(\cdot)$ denotes the median, $\operatorname{MAD}(\cdot)$ denotes the median absolute deviation, and $\epsilon$ avoids numerical instability. Both sets of statistics are computed on the same shared valid and sufficiently confident support. A positive, nondegenerate MAD ratio preserves the relative teacher ordering; its offset and scale remain anchored to $T_1$. Nonpositive aligned inverse depths are excluded, and a degenerate MAD activates the $T_1$ fallback. If too few valid pixels are available, the model falls back to $T_1$ instead of forcing an unstable alignment.

After this step, the three teachers are represented in a roughly unified inverse-depth space:
\begin{equation}
Z_1,\quad Z_2^{a},\quad Z_3.
\end{equation}

\subsubsection{Teacher Disagreement and Dynamic Routing}

UMT-DD measures disagreement among teachers in a pixel-wise manner. We compute three relative disagreement maps:
\begin{equation}
a_{12}(p)=
\frac{|Z_2^{a}(p)-Z_1(p)|}{|Z_1(p)|+\epsilon},
\end{equation}
\begin{equation}
a_{13}(p)=
\frac{|Z_3(p)-Z_1(p)|}{|Z_1(p)|+\epsilon},
\end{equation}
\begin{equation}
a_{23}(p)=
\frac{|Z_2^{a}(p)-Z_3(p)|}{|Z_1(p)|+\epsilon}.
\end{equation}
These terms describe the conflicts between the relative teacher and the stable teacher, between the metric teacher and the stable teacher, and between the relative and metric teachers. This is important because teacher confidence alone is not enough. A teacher can have a high confidence proxy while disagreeing with the anchor. Such disagreement does not identify which teacher is correct. Because both the normalization and the scores refer to $T_1$, the rule is asymmetric and can suppress a correct alternative when the anchor is wrong.

The initial routing scores are defined as
\begin{equation}
s_1(p)=\beta_1,
\end{equation}
\begin{equation}
s_2(p)=c_2(p)\exp(-\alpha a_{12}(p)),
\end{equation}
\begin{equation}
s_3(p)=c_3(p)\exp(-\alpha a_{13}(p)),
\end{equation}
where $c_2$ and $c_3$ are the confidence maps of $T_2$ and $T_3$, $\alpha$ controls the penalty from disagreement, and $\beta_1$ is a constant score for the stable teacher. Invalid teacher locations are masked before normalization. The routing weights are then obtained with temperature-scaled softmax:
\begin{equation}
\begin{aligned}
\ell_k(p)
&=
\begin{cases}
\dfrac{\log\!\left(s_k(p)+\epsilon\right)}{\tau},
& \text{if teacher } k \text{ is valid at } p,\\[1mm]
-\infty,
& \text{otherwise},
\end{cases}
\\[2mm]
\tilde{w}_k(p)
&=
\frac{\exp\!\left(\ell_k(p)\right)}
{\displaystyle\sum_{j=1}^{3}\exp\!\left(\ell_j(p)\right)}.
\end{aligned}
\label{eq:teacher_routing_weights}
\end{equation}

To avoid losing the stable teacher anchor in difficult nighttime regions, the weight of $T_1$ is lower-bounded:
\begin{equation}
w_1(p)=\eta+(1-\eta)\tilde{w}_1(p),
\end{equation}
\begin{equation}
w_k(p)=(1-\eta)\tilde{w}_k(p),\quad k\in\{2,3\},
\end{equation}
where $\eta$ is the anchor mixing coefficient. The reported setting uses $\eta=0.40$, so the realized $T_1$ weight is at least 0.40. This is a regularization choice, not an accuracy guarantee. It also makes a systematic $T_1$ error difficult to override. The anchor floor is applied only when $T_1$ is valid. When $T_1$ is invalid, weights are normalized over the remaining valid teachers without the anchor floor. Pixels with no valid teacher receive no pseudo-depth supervision. The fused inverse-depth target is
\begin{equation}
Z_f(p)=w_1(p)Z_1(p)+w_2(p)Z_2^{a}(p)+w_3(p)Z_3(p).
\end{equation}

\subsubsection{Reliability Regions and Knowledge Types}

Weighted fusion is not used indiscriminately in regions where the teachers strongly disagree, since averaging incompatible predictions may produce an intermediate depth with no clear geometric meaning. We first determine the validity of each teacher prediction. Let $v_k(p)\in\{0,1\}$ indicate whether teacher $T_k$ is valid at pixel $p$. A prediction is considered valid when it is available, finite, and within the admissible range of the corresponding teacher. For $T_2$ and $T_3$, the confidence value must also satisfy
\begin{equation}
c_k(p)\geq\xi_k,\qquad k\in\{2,3\},
\end{equation}
where $\xi_k$ is the confidence threshold for teacher $T_k$. The confidence maps $c_2$ and $c_3$ are confidence proxies cached together with the corresponding depth predictions. They are used as teacher-specific selection scores rather than calibrated probabilities of depth accuracy.

At each pixel, the set of valid teacher pairs is defined as
\begin{equation}
\mathcal{P}(p)=
\left\{
(i,j)\in\left\{(1,2),(1,3),(2,3)\right\}:
v_i(p)v_j(p)=1
\right\}.
\end{equation}
The combined disagreement is computed only from the valid pairs:
\begin{equation}
A(p)=
\frac{1}{|\mathcal{P}(p)|}
\sum_{(i,j)\in\mathcal{P}(p)}
a_{ij}(p),
\qquad |\mathcal{P}(p)|>0.
\end{equation}
Thus, an invalid teacher does not contribute to the disagreement estimate. The set of pixels with at least one valid teacher pair is
\begin{equation}
\Omega_A=
\left\{
p\in\Omega:
|\mathcal{P}(p)|>0
\right\}.
\end{equation}

For each image, the lower and upper disagreement thresholds are obtained from the valid values of $A(p)$:
\begin{equation}
\begin{aligned}
\theta_{\mathrm{low}}
&=
\operatorname{Quantile}_{q_{\mathrm{low}}}
\left(
\left\{
A(p):p\in\Omega_A
\right\}
\right),
\\
\theta_{\mathrm{high}}
&=
\operatorname{Quantile}_{q_{\mathrm{high}}}
\left(
\left\{
A(p):p\in\Omega_A
\right\}
\right),
\end{aligned}
\end{equation}
where $0<q_{\mathrm{low}}<q_{\mathrm{high}}<1$ are fixed quantile levels. A pixel in $\Omega_A$ is assigned to the low-disagreement region when $A(p)\leq\theta_{\mathrm{low}}$ and as a conflict pixel when $A(p)\geq\theta_{\mathrm{high}}$. Pixels between the two thresholds are marked as uncertain. If $p\notin\Omega_A$, the available teacher evidence is insufficient to estimate cross-teacher disagreement, so the pixel is also assigned to the uncertain region and uses the stable-teacher fallback when applicable.

The image-wise quantiles allow the routing thresholds to follow the disagreement distribution of each image rather than imposing a single absolute threshold on all nighttime scenes. The quantile levels $q_{\mathrm{low}}$ and $q_{\mathrm{high}}$, together with the confidence thresholds $\xi_2$ and $\xi_3$, are fixed before evaluation and are not selected using test-set depth labels.

Reliability refers to a supervision-routing score rather than a calibrated conditional accuracy. Per-image quantiles designate a low-disagreement fraction even when all teachers are inaccurate. The masks therefore express relative teacher consistency rather than an independent guarantee of geometric accuracy. Based on these masks, confidence proxies, and local ordinal agreement, UMT-DD constructs four privileged supervision-category targets:
\begin{itemize}
\item \textbf{Absolute:} teachers have low disagreement and the fused inverse depth is used as a pointwise target.
\item \textbf{Relation:} metric values are in conflict, but at least two teachers agree on the local near-far order.
\item \textbf{T1:} the region is uncertain and the model falls back to the stable teacher anchor.
\item \textbf{Ignore:} the region has strong conflict and insufficient local relation evidence, so pseudo-depth supervision is reduced.
\end{itemize}

The relation target is obtained by checking local depth-change directions. For neighboring pixels $p$ and $q$, teacher $k$ gives a sign:
\begin{equation}
r_k(p,q)=\operatorname{sign}(Z_k(p)-Z_k(q)).
\end{equation}
Teacher validity is checked at both endpoints of a pair. The majority rule uses a majority sign when at least two valid teachers agree on a nonzero order. This defines an ordinal target, but it is not an independent reliability test. With three valid teachers and no ties, a binary majority always exists. Thus, majority agreement alone cannot establish that a selected order is more accurate than an unselected one. The ordinal target is used as weaker structural supervision in regions where pointwise inverse-depth predictions conflict; its correctness remains limited by correlated teacher errors.

\subsubsection{Privileged Reliability Head}

The student predicts a four-class reliability map from its last encoder feature. For a ResNet-18 encoder, this feature has 512 channels at a stride of 32. The reliability head comprises a $3\times3$ convolution, an ELU activation, a $1\times1$ convolution, and bilinear upsampling:
\begin{equation}
P=\operatorname{Softmax}(h_\phi(F_4)),
\end{equation}
where the four channels correspond to Absolute, Relation, T1, and Ignore. The head is used during training and discarded at inference.

The rule-generated target is denoted by the one-hot map $Y_{\mathrm{rule}}$. To retain the rule target as the principal supervision source, we define the training-time routing map as
\begin{equation}
G=\gamma Y_{\mathrm{rule}}
+(1-\gamma)\operatorname{stopgrad}(P),
\qquad 0\leq\gamma\leq1.
\end{equation}
Here, $\operatorname{stopgrad}(\cdot)$ prevents the depth losses from changing the reliability prediction merely to suppress difficult training pixels. The channels of $G$ are denoted by $G_{\mathrm{abs}}$, $G_{\mathrm{rel}}$, $G_{\mathrm{t1}}$, and $G_{\mathrm{ign}}$.

For a nonnegative pixel weight $W$, define a normalized robust regression loss
\begin{equation}
\mathcal{E}(X,Y;W)=
\frac{\sum_p W(p)\rho\!\left(X(p)-Y(p)\right)}
{\sum_p W(p)+\epsilon},
\end{equation}
where $\rho$ denotes the robust regression penalty. The normalization makes the contribution independent of the number of selected pixels. Empty masks yield zero loss. The fused-depth and stable-teacher losses are
\begin{equation}
\mathcal{L}_{\mathrm{fused}}
=\mathcal{E}(\hat Z,Z_f;G_{\mathrm{abs}}),
\end{equation}
\begin{equation}
\mathcal{L}_{\mathrm{T1}}
=\mathcal{E}(\hat Z,Z_1;G_{\mathrm{t1}}).
\end{equation}
Pixels assigned to Ignore receive zero rule-based pseudo-depth weight but can receive nonzero weight through the predicted-probability mixture when $\gamma<1$. Thus Ignore is a soft category, rather than an unconditional loss mask. Such pixels may still contribute to other applicable training terms, such as valid reference-frame consistency or smoothness.

For a neighboring pair $(p,q)$, let $r(p,q)\in\{-1,+1\}$ be the majority-agreed inverse-depth ordering. We assign the pair a reliability weight
\begin{equation}
W_{\mathrm{rel}}(p,q)
=\min\!\left(G_{\mathrm{rel}}(p),G_{\mathrm{rel}}(q)\right).
\end{equation}
A margin-based ordinal loss penalizes an incorrect or insufficient ordering:
\begin{equation}
\mathcal{L}_{\mathrm{ord}}=
\frac{
\sum_{(p,q)}W_{\mathrm{rel}}(p,q)
\operatorname{softplus}\!\left(
\frac{m-r(p,q)[\hat Z(p)-\hat Z(q)]}{T_o}
\right)}
{\sum_{(p,q)}W_{\mathrm{rel}}(p,q)+\epsilon},
\end{equation}
where $m\geq0$ is the ordering margin and $T_o>0$ controls the softness of the penalty. Since a larger inverse depth means a nearer point, $r(p,q)=+1$ requires $\hat Z(p)>\hat Z(q)$.

The reliability head is trained against the rule-generated classes:
\begin{equation}
\mathcal{L}_{\mathrm{cls}}
=-\frac{1}{|\Omega|}
\sum_{p\in\Omega}\sum_{c=1}^{4}
Y_{\mathrm{rule}}^c(p)\log\!\left(P^c(p)+\epsilon\right).
\end{equation}
The teacher-routing objective is
\begin{equation}
\mathcal{L}_{\mathrm{route}}
=\lambda_{\mathrm{t1}}\mathcal{L}_{\mathrm{T1}}
+\lambda_{\mathrm{f}}\mathcal{L}_{\mathrm{fused}}
+\lambda_{\mathrm{o}}\mathcal{L}_{\mathrm{ord}}
+\lambda_{\mathrm{cls}}\mathcal{L}_{\mathrm{cls}}.
\end{equation}
In practice, $\mathcal{L}_{\text{T1}}$ is kept as a stable anchor, $\mathcal{L}_{\text{fused}}$ mainly acts on reliable absolute regions, $\mathcal{L}_{\text{ord}}$ acts on conflict regions with stable local order, and $\mathcal{L}_{\mathrm{cls}}$ trains the reliability head. The head learns the heuristic classes, not ground-truth depth-error probabilities.

\subsubsection{Training-Time Reference Constraints}

\label{sec:reference_spec}

Reference frames provide geometric constraints in addition to the framewise teacher targets. This branch follows the motion and structure prior approach of Syn2Real-Depth \cite{yan2025syn2real}, including matching evidence and a daytime depth-distribution prior. The adaptation procedure supplies additional motion and distribution constraints; consistency with those constraints does not certify that a teacher target is correct. Occlusion, moving objects, inaccurate pose, and changing illumination can all invalidate a reference match.

The reference constraints combine geometric validity, image reconstruction, feature matching, and depth-distribution regularization as follows.

Let $D_t=1/\hat Z_t$, $K$ be the intrinsics after resizing, and $T_{t\to t'}$ transform target-camera coordinates to the reference camera. For homogeneous pixel $\bar p$, define
\begin{equation}
X'=T_{t\to t'}[D_t(p)K^{-1}\bar p;1],\quad
p'=\pi(KX'_{1:3}),\quad z'=X'_3,
\end{equation}
where $\pi$ divides by the third coordinate. Image or feature samples at $p'$ use bilinear interpolation. With reference depth $D_{t'}$ in the same scale, define
\begin{equation}
e_z(p)=\frac{|z'-D_{t'}(p')|}{z'+D_{t'}(p')+\epsilon}.
\end{equation}
Let $M_v$ indicate an in-bounds projection with positive finite depths and an available reference sample. Define $M_z=\mathbf1[e_z<\tau_z]$. An identity-reprojection test $M_a$ keeps pixels for which warping improves the image reconstruction; it may reject stationary-camera sequences and is not a general dynamic-object detector. The detached reference weight is
\begin{equation}
R_{\mathrm{ref}}(p)=\operatorname{stopgrad}
\left[M_v(p)M_z(p)M_a(p)e^{-\kappa e_z(p)}\right].
\end{equation}
Here $\tau_z>0$ and $\kappa\geq0$ control consistency rejection and weighting. This consistency test is internal evidence, not an independent correctness label. For normalized nonnegative weights, let
\begin{equation}
\langle h\rangle_R=
\frac{\sum_pR(p)h(p)}{\sum_pR(p)+\epsilon}.
\end{equation}
The reference reconstruction loss is
\begin{equation}
\mathcal L_{\mathrm{ref}}=
\left\langle
\lambda_s\frac{1-\operatorname{SSIM}(I_t,\tilde I_{t'})}{2}
+(1-\lambda_s)\|I_t-\tilde I_{t'}\|_1
\right\rangle_{R_{\mathrm{ref}}}.
\end{equation}
For a frozen matching encoder $\phi$, we define the feature-warp matching loss using cosine distance:
\begin{equation}
\mathcal L_{\mathrm{match}}=
\left\langle
1-\frac{\phi(I_t)(p)^\top\phi(I_{t'})(p')}
{\|\phi(I_t)(p)\|_2\|\phi(I_{t'})(p')\|_2+\epsilon}
\right\rangle_{R_{\mathrm{ref}}}.
\end{equation}
The matching encoder is frozen, while bilinear sampling allows the matching loss to constrain the student depth and the relative pose through the projected coordinates.

For the distribution term, we use $B=257$ equal-width depth bins with centers $b_j$, width $\Delta$, and a soft assignment
\begin{equation}
a_j(d)=
\sigma\left(\frac{d-b_j+\Delta/2}{h}\right)
-\sigma\left(\frac{d-b_j-\Delta/2}{h}\right),
\end{equation}
where $h>0$ is the assignment bandwidth. We average $a_j$ over valid predicted depths, add $\epsilon$, and normalize over bins to obtain $H_t(j)$. The daytime prior $H_{\mathrm{day}}$ is constructed from daytime training predictions using the same clipping and binning rules and remains frozen during adverse-condition adaptation. Following the distribution-prior principle in \cite{yan2025syn2real}, the regularization loss is
\begin{equation}
\mathcal L_{\mathrm{dist}}=
\sum_{j=1}^{B}H_t(j)
\log\frac{H_t(j)}{H_{\mathrm{day}}(j)}.
\end{equation}
The prior uses only training predictions and requires no evaluation-set labels. Differences between daytime and nighttime scene composition can nevertheless bias this distribution constraint.

All teachers and reference targets are detached. A frozen matching encoder can still transmit gradients to sampled coordinates, and therefore to student depth and pose. Pose optimization, where enabled, is separate from the frozen teacher parameters. No reference frames or matching computations are used by the deployed single-frame depth predictor.

\subsection{Relative Illumination Geometry Adapter}

Reliability-guided geometry filtering improves the supervision, but the student still has to learn from degraded nighttime images. Night images contain strong local artifacts such as headlights, dark-region noise, reflective roads, and rain-induced highlights. These artifacts first affect the shallow features of the encoder, where local edges and textures are formed. If they are absorbed as normal edges, the decoder may produce false depth discontinuities. We therefore adapt the differencing-center ideas of LDCNet \cite{yan2024ldc} into a Relative Illumination Geometry Adapter (RIGA) in the early encoder stages. The adapter is not supplied with teacher confidence or routing maps.

\begin{figure}[!htbp]
\centering
\includegraphics[width=\linewidth]{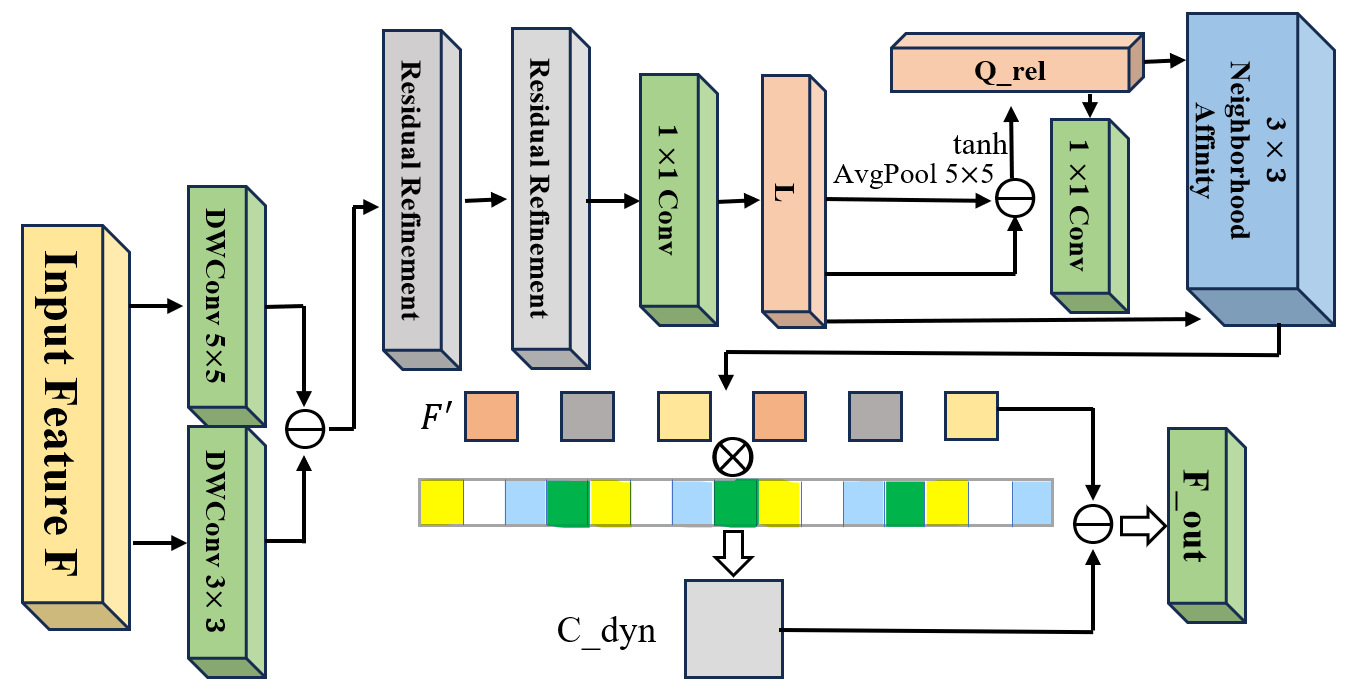}
\caption{Detailed structure of the Relative Illumination Geometry Adapter (RIGA). RIGA estimates local relative light response, predicts neighborhood affinity, builds a dynamic light-consistent center, and injects the adapted feature through a bounded residual gate.}
\label{fig:riga_detail}
\end{figure}

The detailed structure of RIGA is shown in Fig.~\ref{fig:riga_detail}. The module does not enhance the RGB image directly; instead, it adapts shallow features according to local relative illumination and light-consistent neighborhood aggregation. This design is particularly useful near over-exposed streetlights, headlights, and reflective road regions, where strong brightness changes may look like geometric edges but should not always be treated as depth discontinuities.

RIGA is not designed to enhance the brightness of the RGB image. Its goal is to help shallow features distinguish real geometric variation from pseudo structures caused by local illumination changes. In our student network, two independent RIGA blocks are inserted after the first and second residual stages of the ResNet encoder:
\begin{equation}
F_1^{\prime}=\operatorname{RIGA}_1(F_1),
\end{equation}
\begin{equation}
F_2^{\prime}=\operatorname{RIGA}_2(F_2),
\end{equation}
where $F_1$ and $F_2$ are early encoder features. These two stages are chosen because they still preserve local boundaries and textures, which are most directly affected by low-light artifacts.

\subsubsection{Local Light-Contrast Estimation}

Given an input feature map $F$, RIGA first compares local responses under different receptive fields. Two depthwise convolutions are applied:
\begin{equation}
F_{\text{large}}=\operatorname{DWConv}_{5\times5}(F),
\end{equation}
\begin{equation}
F_{\text{small}}=\operatorname{DWConv}_{3\times3}(F).
\end{equation}
The initial contrast feature is computed as
\begin{equation}
U_0=\operatorname{GN}(F_{\text{large}}-F_{\text{small}}),
\end{equation}
where $\operatorname{GN}(\cdot)$ denotes group normalization. The difference between large- and small-receptive-field responses provides a lightweight estimate of local feature disturbance induced by nonuniform illumination. Since the convolutions are depthwise, this operation introduces only a small number of additional parameters.

The contrast estimate is then refined by a residual update:
\begin{equation}
U_{k+1}=U_k+\operatorname{Refine}([U_k,U_0]),
\end{equation}
where $[\cdot,\cdot]$ denotes channel concatenation. The refinement block contains a $1\times1$ convolution, group normalization, and GELU activation. This is not a recurrent network; it only performs a small number of residual refinements on the current feature map.

\subsubsection{Relative-Light Neighborhood Affinity}

Instead of estimating absolute brightness, RIGA uses local relative illumination. The refined contrast feature is first projected to a single-channel light-response logit:
\begin{equation}
L=\operatorname{Conv}_{1\times1}(U).
\end{equation}
Then the local mean trend is removed:
\begin{equation}
Q_{\text{rel}}
=
\tanh\left(
L-\operatorname{AvgPool}_{5\times5}(L)
\right).
\end{equation}
Here, $Q_{\text{rel}}$ is a learned feature response after local trend removal. Its sign is relative to the surrounding learned logits; it is not a calibrated estimate of physical illumination or RGB brightness. Whether it improves depth over absolute-response or fixed-center alternatives is an experimental question.

To construct local neighborhood affinity, the original feature is first reduced:
\begin{equation}
F_r=\operatorname{GELU}(\operatorname{Conv}_{1\times1}(F)).
\end{equation}
The reduced feature and relative light-response map are concatenated to predict affinity logits for a $3\times3$ neighborhood:
\begin{equation}
A_{\text{logit}}=\operatorname{Conv}_{3\times3}([F_r,Q_{\text{rel}}]).
\end{equation}
For each neighbor $j$, we compute the relative light-response distance to the center pixel:
\begin{equation}
\Delta Q_j(p)=
|Q_{\text{rel}}(p+o_j)-Q_{\text{rel}}(p)|,
\end{equation}
where $o_j$ denotes one of the nine offsets in the $3\times3$ neighborhood. The affinity logits are penalized by this local response distance:
\begin{equation}
A'_j(p)=A_{\text{logit},j}(p)-T\Delta Q_j(p),
\end{equation}
\begin{equation}
A_j(p)=
\frac{\exp(A'_j(p))}
{\sum_l\exp(A'_l(p))}.
\end{equation}
Thus, neighbors with strong local light-response differences are less likely to dominate the aggregation. This helps avoid mixing features across headlights, reflective regions, or sharp bright-dark boundaries.

\subsubsection{Dynamic Neighborhood Center}

Using the neighborhood affinity, RIGA builds a dynamic local center:
\begin{equation}
C_{\text{dyn}}(p)=
\sum_j A_j(p)F(p+o_j).
\end{equation}
This center is not a fixed average pooling result. It is determined by both local features and relative light-response similarity. The difference between the current feature and this dynamic center is
\begin{equation}
\Delta F(p)=F(p)-C_{\text{dyn}}(p).
\end{equation}
This difference describes the local structure of a position relative to its light-consistent neighborhood, rather than relative to a fixed convolutional center.

The adapted feature is obtained from the concatenation of the original feature, the dynamic-center difference, and the relative light-response map:
\begin{equation}
F_{\text{adp}}=A_{\theta}([F,\Delta F,Q_{\text{rel}}]),
\end{equation}
where $A_{\theta}(\cdot)$ is a lightweight adaptation block consisting of a $1\times1$ convolution, group normalization, GELU activation, a $3\times3$ depthwise convolution, group normalization, and GELU activation.

Finally, RIGA uses a conservative residual output. The local disturbance strength is estimated from the magnitude of the relative light response:
\begin{equation}
S=|Q_{\text{rel}}|,
\end{equation}
\begin{equation}
g=\sigma(\operatorname{Conv}_{3\times3}(S)).
\end{equation}
A bounded residual scale is also learned:
\begin{equation}
s=0.5\sigma(\mu),
\end{equation}
where $\mu$ is a learnable parameter. The final output is
\begin{equation}
F_{\text{out}}=F+s\cdot g\odot F_{\text{adp}}.
\end{equation}
The residual coefficient satisfies $0<s<0.5$ and $0<g<1$. Neither the convolutional gate nor the scale enforces a monotonic relationship between physical illumination disturbance and adaptation strength. Moreover, bounding these coefficients does not bound the norm of $F_{\mathrm{adp}}$. The expression controls the residual coefficient; stronger claims about illumination selectivity or feature stability require measurement.

RIGA does not take the reliability map from the teacher-routing branch as an input. The connection between the two components is through training: the selected supervision produces losses whose gradients update the whole student network, including the RIGA blocks. This keeps the feature adapter simple and avoids coupling the local illumination module with the privileged teacher-routing rules.

\subsection{Loss Function}

The overall objective combines teacher supervision, reference-frame geometry, and edge-aware smoothness:
\begin{equation}
\begin{aligned}
\mathcal{L}
={}&
\lambda_{\mathrm{t1}}\mathcal{L}_{\mathrm{T1}}
+\lambda_{\mathrm{f}}\mathcal{L}_{\mathrm{fused}}
+\lambda_{\mathrm{o}}\mathcal{L}_{\mathrm{ord}}
+\lambda_{\mathrm{cls}}\mathcal{L}_{\mathrm{cls}}
\\
&+
\lambda_{\mathrm{geo}}
\left(
\mathcal{L}_{\mathrm{ref}}
+\lambda_{\mathrm{match}}\mathcal{L}_{\mathrm{match}}
+\lambda_{\mathrm{dist}}\mathcal{L}_{\mathrm{dist}}
\right)
+\lambda_{\mathrm{sm}}\mathcal{L}_{\mathrm{sm}}.
\end{aligned}
\label{eq:total_loss}
\end{equation}

The first four terms correspond to the teacher-routing objective. $\mathcal{L}_{\mathrm{T1}}$ retains the stable teacher as a fallback in uncertain regions, while $\mathcal{L}_{\mathrm{fused}}$ supervises pixels for which the teacher predictions are sufficiently consistent. When the teachers disagree on inverse-depth values but preserve a reliable local ordering, $\mathcal{L}_{\mathrm{ord}}$ provides relative geometric supervision. The classification term $\mathcal{L}_{\mathrm{cls}}$ trains the four-class reliability head. Pixels assigned to Ignore receive reduced pseudo-depth supervision rather than being removed from all loss terms.

The reference-frame terms provide an additional cross-view constraint. $\mathcal{L}_{\mathrm{ref}}$ measures reliability-weighted image reconstruction, $\mathcal{L}_{\mathrm{match}}$ encourages consistency with valid local matches, and $\mathcal{L}_{\mathrm{dist}}$ regularizes the predicted depth distribution. These terms are used together because raw photometric reconstruction alone is unreliable in dark, reflective, or textureless regions.

We further use an edge-aware smoothness loss. Let
\begin{equation}
\bar{Z}(p)=
\frac{\hat Z(p)}
{\frac{1}{|\Omega|}\sum_{q\in\Omega}\hat Z(q)+\epsilon}
\end{equation}
be the mean-normalized predicted inverse depth. The smoothness term is
\begin{equation}
\mathcal{L}_{\mathrm{sm}}
=
\frac{1}{|\Omega|}
\sum_{p\in\Omega}
\sum_{d\in\{x,y\}}
\left|\partial_d\bar Z(p)\right|
\exp\!\left(-\left\|\partial_d I_t(p)\right\|_1\right).
\label{eq:smoothness_loss}
\end{equation}
where $\partial_x$ and $\partial_y$ denote horizontal and vertical finite differences. The image-gradient weights preserve visible depth boundaries while suppressing isolated variations in locally uniform regions. All teacher predictions are fixed targets. The depth and reliability losses update the student and its training-time head; geometric losses may also update the pose network when the relevant stage enables pose optimization.

\section{Experiments}

\subsection{Datasets and Evaluation Protocol}

We evaluate UMT-DD on nuScenes \cite{caesar2020nuscenes} and Oxford RobotCar \cite{maddern2017robotcar}. For nuScenes, the quantitative results are reported on the 6019-image validation split defined by R4Dyn and followed by md4all, including 602 nighttime images and 1088 rainy images. Night and rain can overlap. UMT-DD, the official md4all checkpoint, DIDAF-Depth \cite{chen2026didaf}, and IAIE\_LDE \cite{cao2026iaielde} are evaluated using the same local evaluator. For these locally evaluated models, the validation images, condition partitions, evaluation crop, valid-depth range, valid-pixel selection, and test-time depth-scaling policy are shared. The two 2026 baselines are evaluated at the common input resolution of $320\times576$. Their locally evaluated scores are distinguished from results quoted directly from the literature. Other published results are included as cross-paper references and may use different evaluation settings.

We report AbsRel, SqRel, RMSE, RMSElog, and threshold accuracy. The formulas below define the metrics over valid pixels within an image; aggregate results follow the common evaluation procedure used for the locally evaluated checkpoints.

Oxford RobotCar is used to examine cross-dataset behavior under nighttime scenes. All methods compared in Table~\ref{tab:robotcar_prior} are trained on nuScenes and evaluated on Oxford RobotCar nighttime scenes under the same experimental conditions. This common cross-dataset setting assesses transfer to a different camera and scene distribution. We report AbsRel, RMSE, and $\delta_1$ to compare nighttime depth accuracy across methods.

For quantitative evaluation, we use the standard metrics commonly adopted in monocular depth estimation. Let $d_i$ and $\hat{d}_i$ denote the ground-truth and predicted depth at valid pixel $i$, respectively, and let $N$ be the number of valid pixels. The absolute relative error (AbsRel), squared relative error (SqRel), root mean squared error (RMSE), and logarithmic RMSE are defined as
\begin{equation}
\mathrm{AbsRel}
=
\frac{1}{N}
\sum_{i=1}^{N}
\frac{|d_i-\hat{d}_i|}{d_i},
\end{equation}
\begin{equation}
\mathrm{SqRel}
=
\frac{1}{N}
\sum_{i=1}^{N}
\frac{(d_i-\hat{d}_i)^2}{d_i},
\end{equation}
\begin{equation}
\mathrm{RMSE}
=
\sqrt{
\frac{1}{N}
\sum_{i=1}^{N}
(d_i-\hat{d}_i)^2
},
\end{equation}
\begin{equation}
\mathrm{RMSE}_{\log}
=
\sqrt{
\frac{1}{N}
\sum_{i=1}^{N}
(\log d_i-\log\hat{d}_i)^2
}.
\end{equation}
We also report the threshold accuracy $\delta_k$, which measures the fraction of valid pixels satisfying
\begin{equation}
\delta_k
=
\frac{1}{N}
\left|
\left\{
i:
\max
\left(
\frac{d_i}{\hat{d}_i},
\frac{\hat{d}_i}{d_i}
\right)
<
1.25^k
\right\}
\right|,
\quad k\in\{1,2,3\}.
\end{equation}
Lower values are better for AbsRel, SqRel, RMSE, and $\mathrm{RMSE}_{\log}$, while higher values are better for $\delta_k$.

\subsection{Implementation Details}

During training, each sample contains the current RGB frame, its neighboring reference frames, the cached relative inverse depth produced by $T_2$, the cached metric depth produced by $T_3$, and the corresponding confidence maps. The predictions of $T_2$ and $T_3$ are generated in advance and loaded from the offline teacher cache. The stable teacher $T_1$ is instead evaluated online when the loss is computed. All three teachers remain frozen throughout training.

The current image is passed through the student encoder, with the two RIGA blocks placed after the first and second residual stages. The decoder then predicts inverse depth at multiple scales. The reliability head takes the final encoder feature as input and predicts the four reliability classes. For each batch, the teacher predictions are aligned to a common inverse-depth space before teacher disagreement, routing weights, and the rule-generated reliability map are computed. The available loss terms are summarized by Eq.~\eqref{eq:total_loss}. Their activation is stage dependent; writing a joint objective does not imply that every term is optimized throughout the full schedule.

We train UMT-DD on nuScenes using a fixed four-stage schedule. The first stage uses one epoch for reliable-supervision learning and RIGA adaptation, followed by 20 epochs of daytime motion matching, 20 epochs of synthetic adverse-condition adaptation, and 10 epochs of real adverse-condition adaptation. Images are processed at a resolution of $320\times576$. All experiments use FP32 precision and a random seed of 42.

The first stage uses a batch size of 16. The learning rates are $1.25\times10^{-5}$ for the base depth network and $5\times10^{-5}$ for the newly introduced modules. In the remaining stages, the batch size is 4 and gradients are accumulated over four iterations, giving an effective batch size of 16. The depth and pose networks are optimized with Adam using an initial learning rate of $1\times10^{-4}$ and no weight decay. A StepLR schedule halves the learning rate every five epochs. The reported model uses the epoch-5 checkpoint from the final real adverse-condition adaptation stage, selected according to nighttime AbsRel on a held-out subset that is not used for final evaluation.

The motion/structure adaptation and distribution-prior mechanisms follow the approach of \cite{yan2025syn2real}.

The student receives no ground-truth depth annotations from the target-domain training split. This does not imply that the pretrained Depth Anything V2 and Metric3D teachers were trained without depth annotations, or that benchmark depth annotations are absent from evaluation. Checkpoint selection uses a held-out subset distinct from the final evaluation split.

At inference time, UMT-DD retains only image normalization, the encoder with the two RIGA blocks, and the depth decoder. The teacher models, cached teacher predictions, reliability head, rule-generated targets, neighboring frames, pose estimation, and reference matching are not used. The deployed network therefore predicts depth from a single RGB image. Image normalization is selected according to the day/night condition label. Teacher outputs, reference frames, and pose estimates are not required at inference.

\subsection{Results on nuScenes}

We compare UMT-DD with representative monocular depth estimation methods for nighttime or adverse conditions, including Lite-Mono \cite{zhang2023litemono}, RNW \cite{wang2021rnw}, md4all \cite{gasperini2023md4all}, DepthDark \cite{zeng2025depthdark}, Diff-Depth \cite{tosi2024diffusion}, SPIdepth \cite{lavreniuk2025spidepth}, PEMA \cite{yang2026pema}, and the 2026 methods DIDAF-Depth \cite{chen2026didaf} and IAIE\_LDE \cite{cao2026iaielde}. Lite-Mono serves as a compact monocular baseline, while md4all is the closest reference method designed for adverse conditions. The controlled local comparisons with md4all, DIDAF-Depth, and IAIE\_LDE use the complete 6019-image nuScenes validation split and the common evaluation settings described above.

On the nighttime subset, UMT-DD reduces AbsRel from 0.1921 for the official md4all checkpoint to 0.1884, corresponding to a relative reduction of approximately 1.93\%. Nighttime RMSE also decreases from 8.5070 to 8.3289. The overall and condition-specific results are reported in Table~\ref{tab:nuscenes_broad_comparison}.

\begin{table*}[!htbp]
\centering
\caption{Comparison on nuScenes, including the 2026 methods DIDAF-Depth and IAIE\_LDE. A superscript $\ast$ identifies a baseline evaluated locally under the same nuScenes evaluation settings as UMT-DD. ACDepth is a published single-frame result; cross-paper entries may use different evaluation settings.}
\label{tab:nuscenes_broad_comparison}
\fontsize{8}{9.5}\selectfont
\setlength{\tabcolsep}{2.5pt}
\begin{adjustbox}{max width=\textwidth}
\begin{tabular}{lcccccccc}
\hline
Method
& \shortstack{All AbsRel\\$\downarrow$}
& \shortstack{Day-clear\\$\downarrow$}
& \shortstack{Day-rain\\$\downarrow$}
& \shortstack{Night\\$\downarrow$}
& \shortstack{Night RMSE\\$\downarrow$}
& $\delta_1 \uparrow$
& Params
& GFLOPs \\
\hline

RNW \cite{wang2021rnw}
& 0.2931
& 0.2872
& 0.2952
& 0.3333
& 10.0980
& 0.4372
& 93.46M
& 25.370 \\

DDC \cite{yang2024ddc}
& --
& --
& --
& 0.2590
& 8.5470
& 0.6410
& 8.7M
& 12.060 \\

Diff-Depth \cite{tosi2024diffusion}
& 0.1464
& 0.1340
& 0.1570
& 0.2190
& 9.1400
& 0.7026
& 332.6M
& 381.63 \\

DepthDark \cite{zeng2025depthdark}
& --
& --
& --
& 0.2100
& 7.7640
& 0.6300
& 97.479M
& 2089.630 \\

SPIdepth \cite{lavreniuk2025spidepth}
& 0.1373
& 0.1270
& 0.1390
& 0.2100
& 9.0580
& 0.6777
& 549.70M
& 834.140 \\

PEMA \cite{yang2026pema}
& 0.1390
& 0.1310
& 0.1410
& 0.1940
& 8.6190
& 0.6904
& 734.93M
& 969.140 \\

md4all$^{\ast}$ \cite{gasperini2023md4all}
& 0.1429
& 0.1366
& 0.1414
& 0.1921
& 8.5070
& 0.7107
& 14.329M
& 24.040 \\

Lite-Mono \cite{zhang2023litemono}
& 0.1444
& 0.1290
& 0.1510
& 0.2460
& 10.500
& 0.6000
& 3.069M
& 5.10 \\

ACDepth \cite{jiang2025acdepth}
& --
& 0.1340
& 0.1377
& 0.1873
& 8.1250
& 0.7114
& --
& -- \\

DIDAF-Depth$^{\ast}$ \cite{chen2026didaf}
& 0.2793
& 0.2720
& 0.3012
& 0.2977
& 8.9203
& 0.5863
& 56.954M
& 200.141 \\

IAIE\_LDE$^{\ast}$ \cite{cao2026iaielde}
& 0.2674
& 0.2606
& 0.2881
& 0.2844
& 6.5208
& 0.6393
& 74.621M
& 181.642 \\

UMT-DD
& 0.1348
& 0.1263
& 0.1405
& 0.1884
& 8.3289
& 0.7242
& 14.431M
& 25.367 \\

\hline
\end{tabular}
\end{adjustbox}
\par\smallskip\begin{minipage}{\linewidth}\fontsize{8}{9.5}\selectfont All, Day-clear, Day-rain, and Night denote AbsRel. The $\delta_1$ column is for Night. The $\ast$ rows report local evaluations rather than the original published benchmark scores. ACDepth values are taken from Table 1 of the original paper; its All and complexity entries are not reported here. For UMT-DD and the two 2026 baselines, Params and GFLOPs describe the inference configuration at $320\times576$, with two operations counted per multiply-add. Complexity figures for other entries follow the reported counting scope and input size of each configuration.\end{minipage}
\end{table*}

Table~\ref{tab:nuscenes_broad_comparison} shows a 1.93\% reduction in Night AbsRel relative to md4all, with a small increase in active parameters. Night RMSE decreases from 8.5070 to 8.3289, and Night $\delta_1$ increases from 0.7107 to 0.7242. These gains characterize the complete framework under the shared local evaluation settings; the runtime cost is examined separately below.

ACDepth \cite{jiang2025acdepth} reports 0.1873 Night AbsRel, 8.1250 RMSE, and 0.7114 $\delta_1$ in its published evaluation. Relative to these listed values, UMT-DD has slightly higher Night AbsRel (0.1884) and RMSE (8.3289), together with higher $\delta_1$ (0.7242). Differences in evaluation protocols, adverse-image generation, and training schedules limit the attribution of this cross-paper comparison to the supervision strategy alone.

The controlled comparison with the two 2026 baselines further characterizes the accuracy--complexity trade-off. UMT-DD reduces Night AbsRel from 0.2977 for DIDAF-Depth and 0.2844 for IAIE\_LDE to 0.1884, corresponding to relative reductions of 36.71\% and 33.76\%, respectively. Night $\delta_1$ increases from 0.5863 and 0.6393 to 0.7242. UMT-DD also obtains lower All, Day-clear, and Day-rain AbsRel than both models. Its inference configuration uses 14.431M parameters and 25.367 GFLOPs, compared with 56.954M and 200.141 GFLOPs for DIDAF-Depth and 74.621M and 181.642 GFLOPs for IAIE\_LDE. The error metrics nevertheless show a trade-off: IAIE\_LDE achieves a lower Night RMSE of 6.5208, compared with 8.3289 for UMT-DD. Thus, UMT-DD offers lower relative error, higher threshold accuracy, and a smaller computational footprint in these comparisons, while IAIE\_LDE retains an advantage in absolute depth RMSE.

Our UMT-DD training experiments use a single random seed; quoted literature results retain their original experimental protocols. A difference in aggregate AbsRel across 602 nighttime images does not establish training reproducibility, and adjacent frames are correlated. The results are point estimates. A paired bootstrap clustered by scene can characterize evaluation-set uncertainty, whereas training variability requires independent seeds. Neither uncertainty estimate can be recovered from the reported aggregate means alone.

\begin{figure}[!htbp]
\centering
\includegraphics[width=\linewidth]{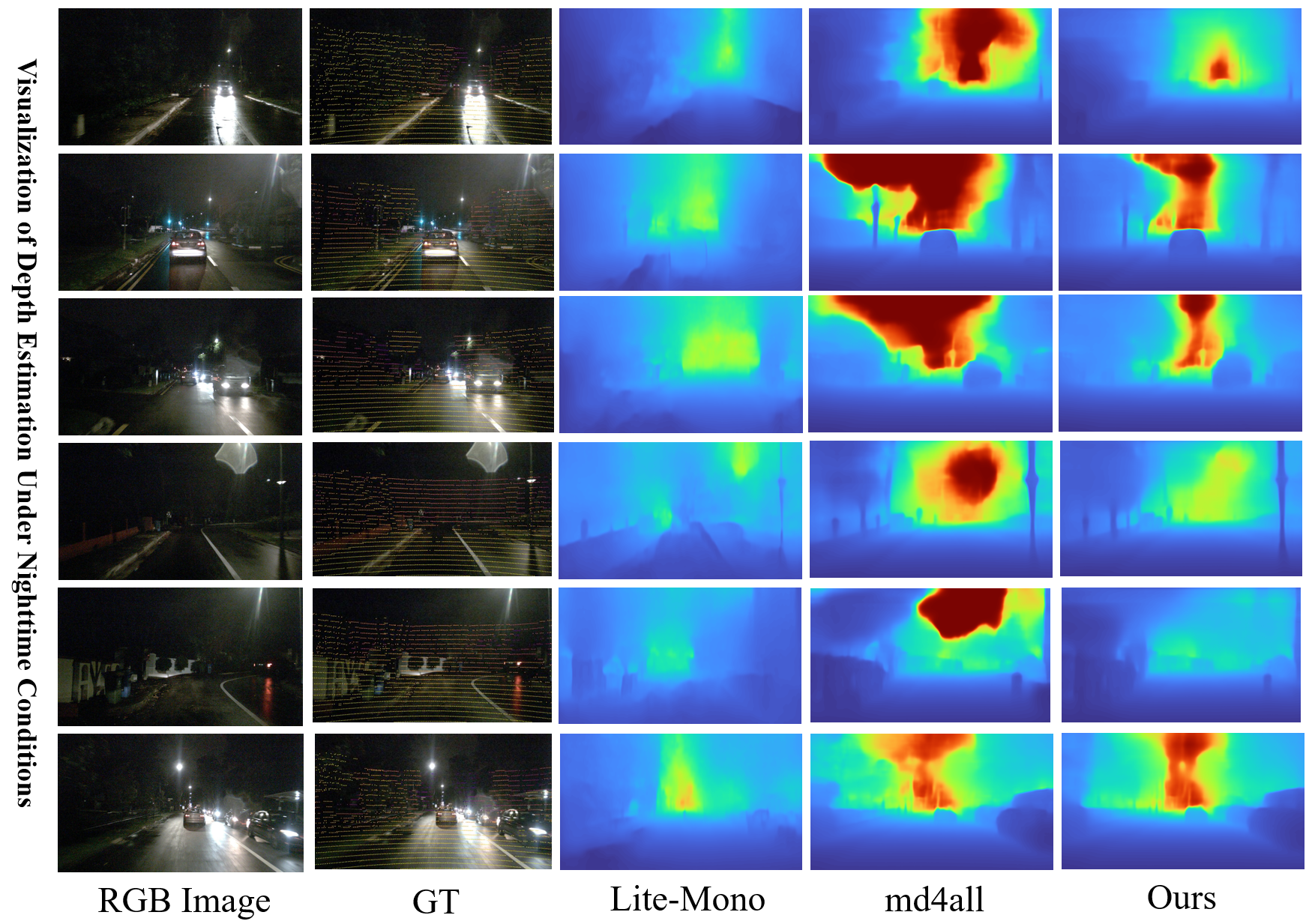}
\caption{Nighttime depth predictions on nuScenes using Lite-Mono and md4all as representative visual references. In the displayed examples, UMT-DD more clearly separates distant structures from the sky and reduces artifacts around overexposed lights. Quantitative comparisons including 2026 methods are reported in Table~\ref{tab:nuscenes_broad_comparison}.}
\label{fig:night_qualitative}
\end{figure}

\begin{figure}[!htbp]
\centering
\includegraphics[width=\linewidth]{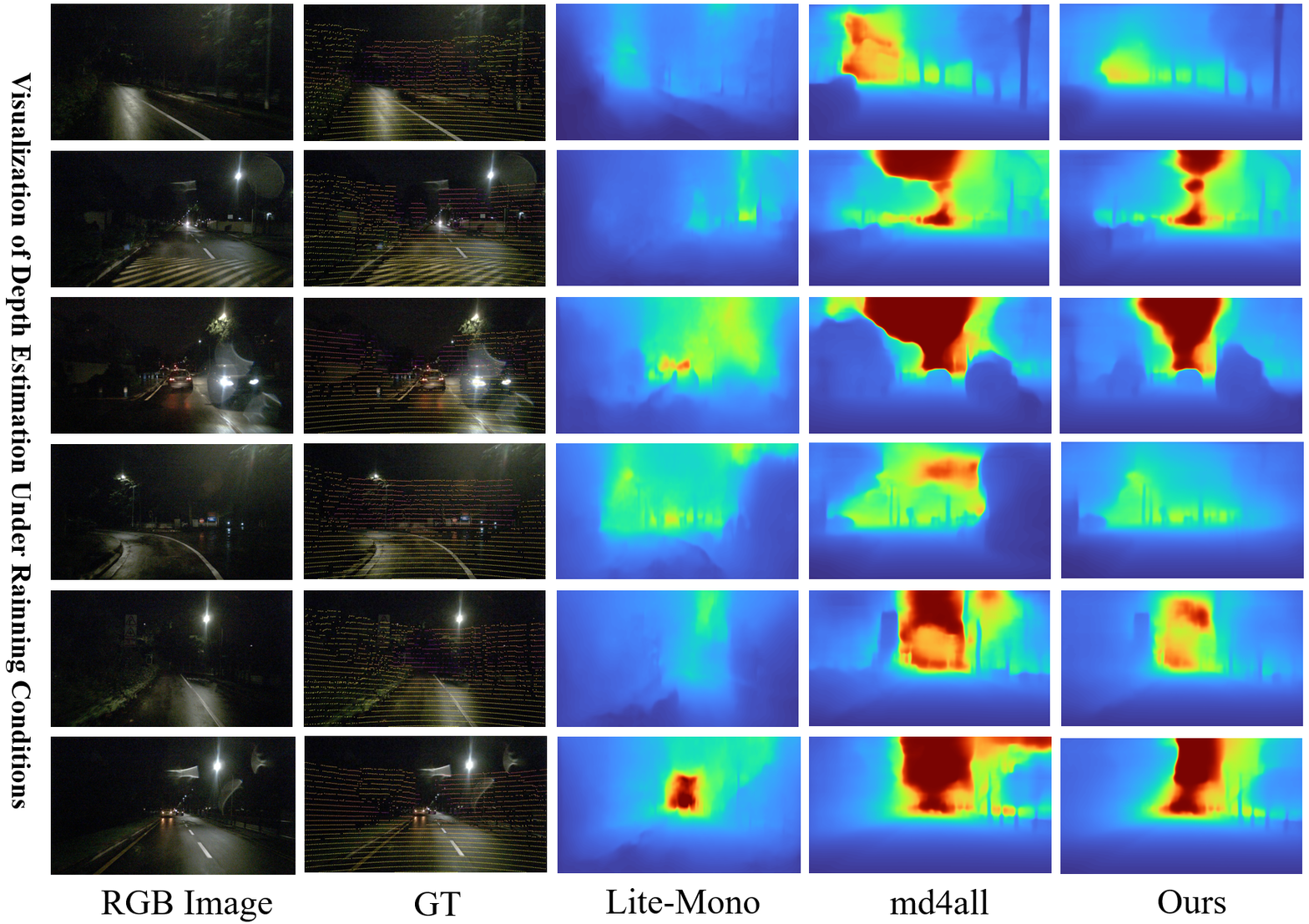}
\caption{Rainy-nighttime depth predictions on nuScenes using the same visual references as Fig.~\ref{fig:night_qualitative}. In the displayed examples, UMT-DD retains clearer distant boundaries and fewer artifacts near wet-road reflections and overexposed lights.}
\label{fig:rain_qualitative}
\end{figure}

Figs.~\ref{fig:night_qualitative} and \ref{fig:rain_qualitative} provide qualitative comparisons under nighttime and rainy-nighttime conditions. We use md4all, the direct adverse-condition reference and anchor teacher, and Lite-Mono, a compact monocular architecture, as consistent visual references for examining local depth structure. This selection complements the broader quantitative comparison in Table~\ref{tab:nuscenes_broad_comparison}, which includes PEMA, DIDAF-Depth, and IAIE\_LDE from 2026. Under the shared local evaluation settings, md4all also retains lower Night AbsRel than DIDAF-Depth and IAIE\_LDE, making it a competitive reference for the displayed nighttime scenes. The examples focus on weak distant structures, sky--scene boundaries, overexposed light sources, and wet-road reflections; aggregate comparisons with the recent methods are reported in the table.

As shown in Fig.~\ref{fig:night_qualitative}, the most visible difference appears near distant sky--scene boundaries. Lite-Mono and md4all may blur the transition between the sky, distant buildings, and structures near the end of the road when image texture is weak. UMT-DD retains a clearer boundary and produces fewer artifacts around overexposed streetlights and headlights.

Rainy nighttime scenes introduce additional reflections from the road surface. As shown in Fig.~\ref{fig:rain_qualitative}, these reflections and strong light sources can produce false structures or obscure far-range regions in the compared predictions. UMT-DD is less sensitive to these disturbances and retains more consistent distant scene boundaries. The difference is therefore not limited to producing smoother depth maps; it is mainly visible in regions where illumination artifacts interfere with the underlying scene geometry.

\subsection{Ablation Study}

\begin{table*}[!htbp]
\centering
\caption{Progressive configurations on the 6019-image evaluation protocol. The first two rows use one adaptation epoch; the final row uses the complete staged schedule. The different training budgets prevent an isolated attribution of the reference branch.}
\label{tab:progressive_ablation}
\fontsize{8}{9.5}\selectfont
\setlength{\tabcolsep}{2pt}
\begin{adjustbox}{max width=\textwidth}
\begin{tabular}{@{}p{82pt}ccccccc@{}}
\hline
Configuration
& \shortstack{All AbsRel\\$\downarrow$}
& \shortstack{Day-clear\\$\downarrow$}
& \shortstack{Day-rain\\$\downarrow$}
& \shortstack{Night\\$\downarrow$}
& \shortstack{Night-rain\\$\downarrow$}
& \shortstack{Night RMSE\\$\downarrow$}
& \shortstack{Night $\delta_1$\\$\uparrow$} \\
\hline

Reliable supervision construction
& 0.1403
& 0.1291
& 0.1475
& 0.2111
& 0.2264
& 8.8000
& 0.7054 \\

+ RIGA
& 0.1385
& 0.1279
& 0.1445
& 0.2069
& 0.2201
& 8.7679
& 0.7051 \\

+ Reference-level verification
& 0.1348
& 0.1263
& 0.1405
& 0.1884
& 0.2002
& 8.3289
& 0.7242 \\

\hline
\end{tabular}
\end{adjustbox}
\end{table*}

The routing-only configuration obtains a Night AbsRel of 0.2111, which is worse than the reported official md4all value of 0.1921. This result does not establish that routing alone improves on the baseline. It could reflect the routing rule, the teacher targets, or the continuation schedule; the present experiment does not distinguish those explanations.

Adding RIGA changes Night AbsRel from 0.2111 to 0.2069 and Night-rain AbsRel from 0.2264 to 0.2201. The first two configurations share the same one-epoch adaptation budget. This comparison characterizes the adapter within the routing configuration; it does not isolate its individual operations from alternative adapter designs. Night $\delta_1$ changes from the reported 0.7054 to 0.7051, so the error reduction is not accompanied by a threshold-accuracy gain at this stage.

The full model obtains 0.1884 Night AbsRel after the longer motion-matching and synthetic-to-real adaptation schedule. The decrease from 0.2069 is the largest observed transition. Because both training budget and training objectives change, it cannot be assigned solely to reference-level verification, nor does it prove an interaction between routing and the reference branch. The current evidence supports the final system result while leaving the independent routing benefit unresolved.

The study evaluates the progressive training configurations rather than a full factorial ablation. In particular, the longer final adaptation stage confounds the independent effects of supervision selection and reference constraints. Comparisons against single-teacher continuation, simple fusion, and alternative adapters under a matched training budget remain directions for further investigation.

\subsection{Cross-Dataset Robustness}

\begin{table*}[!htbp]
\centering
\caption{Cross-dataset comparison on Oxford RobotCar nighttime scenes. All methods are trained on nuScenes and evaluated on RobotCar under the same experimental conditions. Lower AbsRel and RMSE and higher $\delta_1$ indicate better performance.}
\label{tab:robotcar_prior}
\fontsize{8}{9.5}\selectfont
\begin{adjustbox}{max width=\textwidth}
\begin{tabular}{lccc}
\hline
Method / Paper
& \shortstack{RobotCar AbsRel\\$\downarrow$}
& \shortstack{RobotCar RMSE\\$\downarrow$}
& $\delta_1 \uparrow$ \\
\hline
RNW \cite{wang2021rnw} & 0.1205 & 2.9015 & 0.8794 \\
md4all-DD \cite{gasperini2023md4all} & 0.1219 & 3.6040 & 0.8486 \\
DDC \cite{yang2024ddc} & 0.2100 & 5.3860 & 0.6760 \\
Syn2Real-Depth \cite{yan2025syn2real} & 0.1103 & 3.4550 & 0.8615 \\
DepthDark \cite{zeng2025depthdark} & 0.1570 & 4.2840 & 0.7600 \\
PEMA \cite{yang2026pema} & 0.0881 & 2.6430 & 0.8933 \\
SPIdepth \cite{lavreniuk2025spidepth} & 0.1413 & 3.8170 & 0.8377 \\
Diff-Depth \cite{tosi2024diffusion} & 0.1330 & 3.7120 & 0.8395 \\
\hline
UMT-DD & 0.0854 & 2.4128 & 0.9027 \\
\hline
\end{tabular}
\end{adjustbox}
\end{table*}

Table~\ref{tab:robotcar_prior} reports the results under the common nuScenes-to-RobotCar evaluation setting. UMT-DD achieves an AbsRel of 0.0854, an RMSE of 2.4128, and a $\delta_1$ of 0.9027, giving the lowest AbsRel and RMSE and the highest $\delta_1$ among the compared methods. These results support the cross-dataset nighttime depth accuracy of the complete framework under a change in camera and scene distribution.

\begin{figure}[!htbp]
\centering
\includegraphics[width=\linewidth]{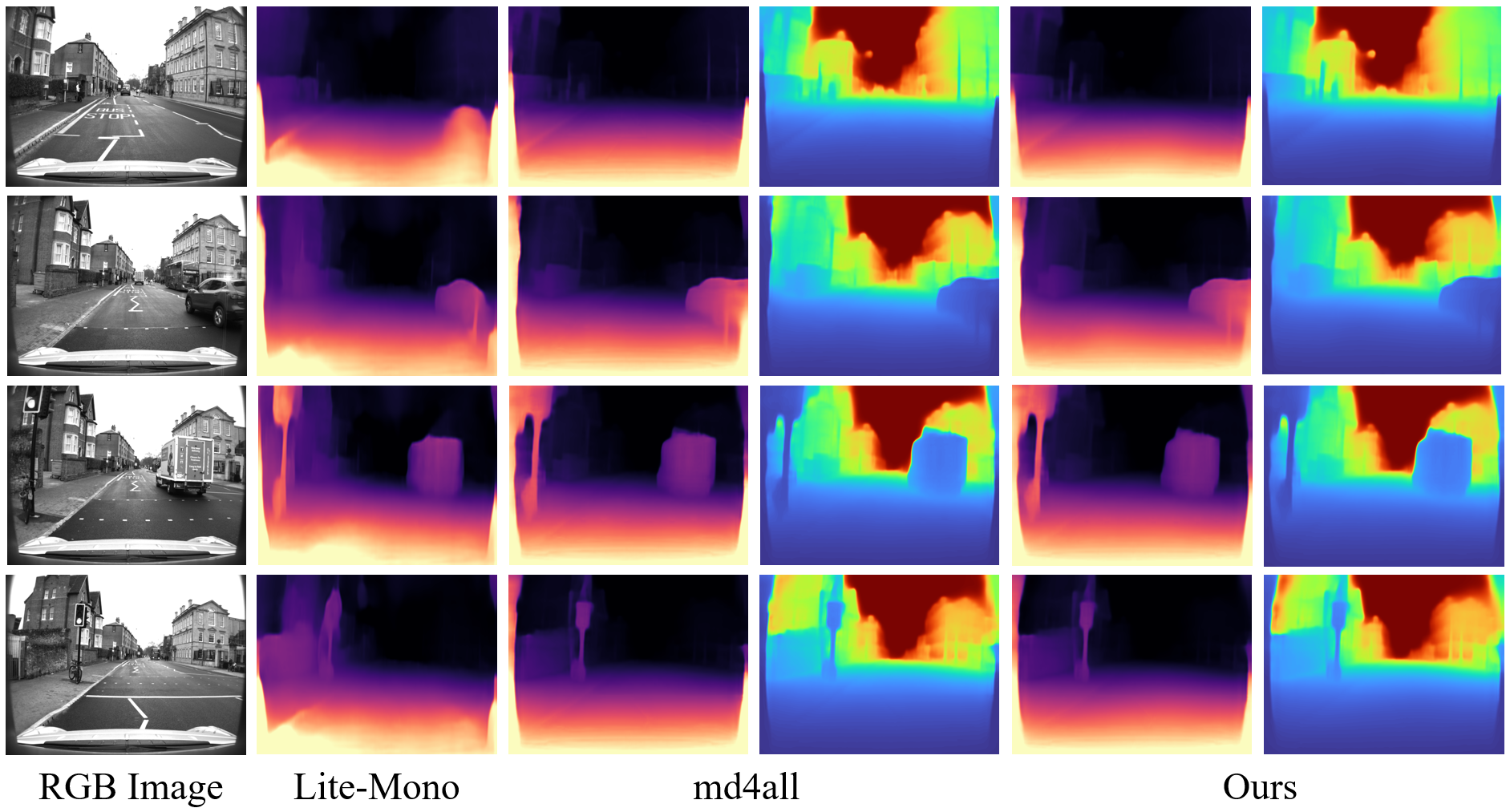}
\caption{Cross-dataset visualization on Oxford RobotCar. The model is trained on nuScenes and directly applied to RobotCar nighttime images. UMT-DD keeps clearer far-range structure.}
\label{fig:robotcar_generalization}
\end{figure}

Fig.~\ref{fig:robotcar_generalization} shows that the same behavior also appears on RobotCar. Although the camera and scene distribution differ from nuScenes, UMT-DD preserves more recognizable far-range geometry and remains less sensitive to strong light exposure. The displayed images illustrate transfer behavior, but independently normalized depth colors cannot establish metric-scale transfer or aggregate accuracy.

\subsection{Real-Scene Validation}

\begin{figure}[!htbp]
\centering
\includegraphics[width=\linewidth]{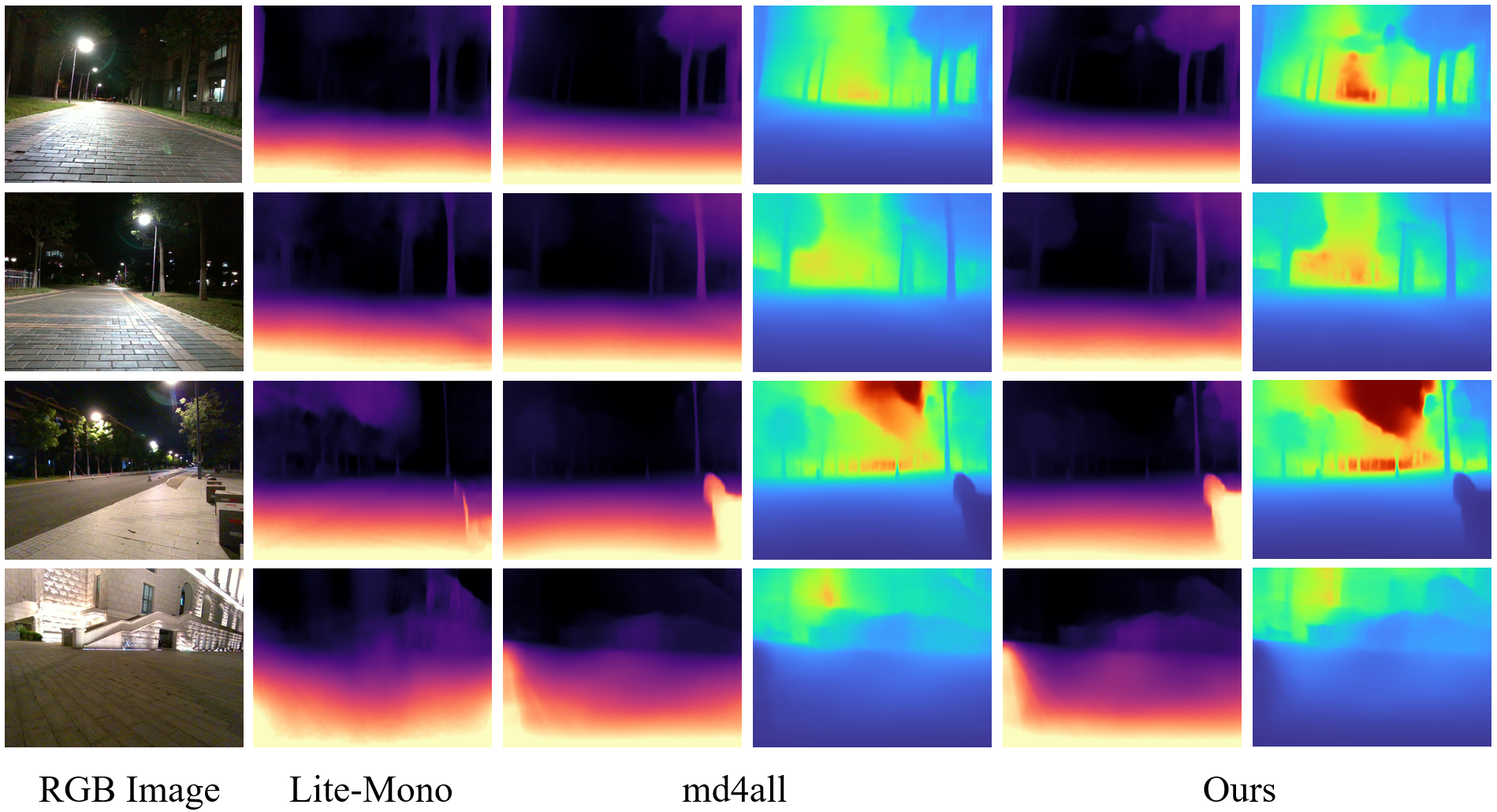}
\caption{Real-scene validation using images captured by an Intel RealSense camera. UMT-DD preserves plausible nighttime depth structure and shows reduced sensitivity to local over-exposure from artificial light sources.}
\label{fig:realsense_validation}
\end{figure}

In addition to benchmark images, we test UMT-DD on nighttime images captured by an Intel RealSense camera. As shown in Fig.~\ref{fig:realsense_validation}, the predicted depth preserves the main scene structure under real captured nighttime illumination. These images provide qualitative evidence only. Without spatially aligned reference depth, they cannot establish improved metric accuracy or absolute-scale transfer to the RealSense camera.

\subsection{Efficiency}

\begin{table*}[!htbp]
\centering
\caption{Single-frame runtime comparison on a Tesla V100. Both rows are reported for single-frame V100 FP32 inference at $320\times576$. Training, image acquisition, and control-loop timing are not included.}
\label{tab:lightweight_comparison}
\fontsize{8}{9.5}\selectfont
\begin{adjustbox}{max width=\textwidth}
\begin{tabular}{lrrrr}
\hline
Method & Active params & GFLOPs & Latency (ms) & FPS \\
\hline
md4all & 14.329M & 24.040 & 5.45 & 183.6 \\
UMT-DD & 14.431M & 25.367 & 9.56 & 104.6 \\
\hline
\end{tabular}
\end{adjustbox}
\end{table*}

UMT-DD contains 14.431M active inference parameters and 12.684 GMAC, or 25.367 GFLOPs when one multiply-add counts as two operations. Relative to md4all, active parameters increase by approximately 0.71\% and the reported convolution/linear operation count by 5.52\%. Measured latency increases by approximately 75.4\%, from 5.45 to 9.56 ms, while throughput falls from 183.6 to 104.6 FPS. The model is compact in parameter count, but the reported implementation is slower than md4all.

The complexity comparison in Table~\ref{tab:nuscenes_broad_comparison} also includes the recent DIDAF-Depth and IAIE\_LDE models. UMT-DD uses fewer parameters and fewer GFLOPs than either baseline while obtaining lower Night AbsRel and higher Night $\delta_1$. This comparison concerns model size and arithmetic cost; no latency advantage over these two methods is inferred without corresponding timing measurements.

FLOPs do not predict latency by themselves. RIGA adds depthwise kernels, neighborhood gathering, normalization, softmax, and elementwise operations, whose memory traffic and launch overhead are not represented adequately by a convolution/linear FLOP count. These are possible explanations for the runtime gap; an operator-level profile is needed to identify its actual source. The measured V100 runtime does not establish end-to-end Orange Pi throughput.

The runtime comparison focuses on UMT-DD and the md4all reference under the reported V100 setup. The FLOP count does not include all memory and scheduling costs, and the training-only teacher inference, offline caches, and multi-stage optimization add resource costs beyond the deployed depth network.

\subsection{Embedded Real-Scene Validation}

\label{sec:embedded_validation}

\begin{figure}[!htbp]
\centering
\includegraphics[width=\linewidth]{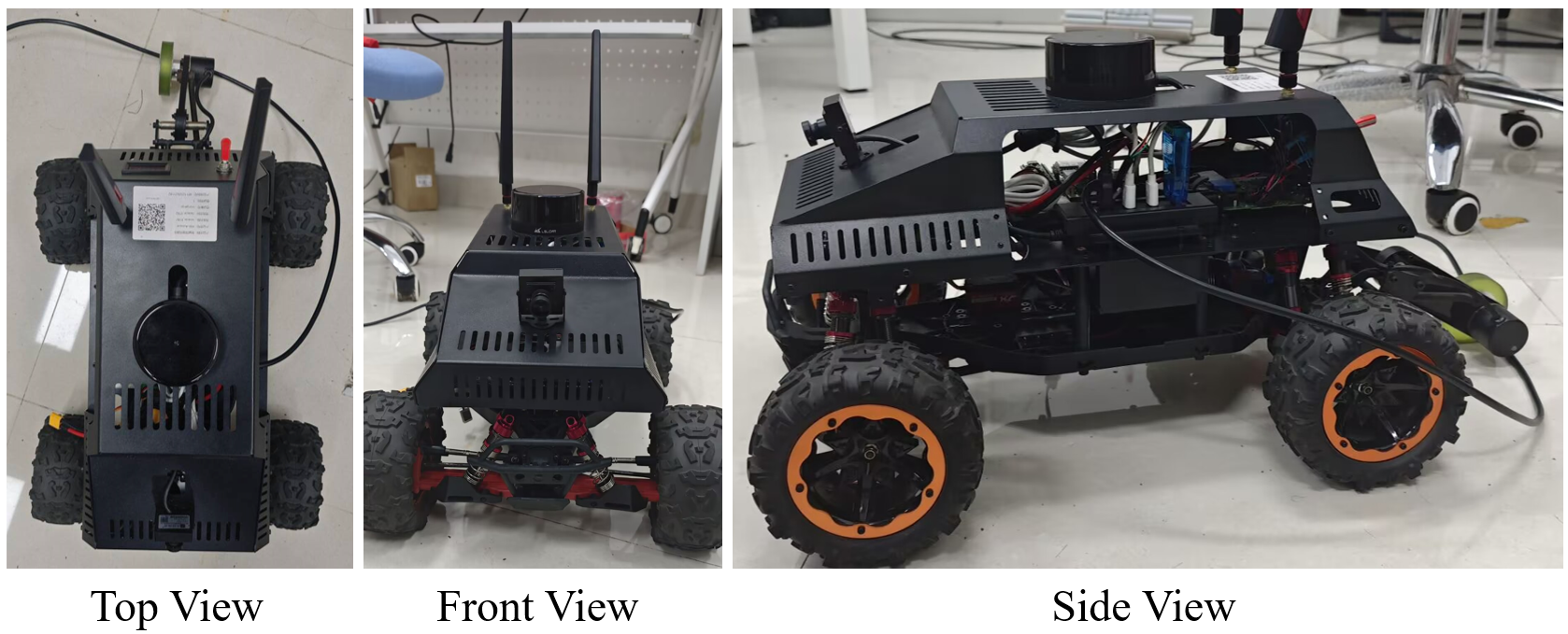}
\caption{Mobile robotic platform used in the embedded experiments. The three views show the vehicle from the top, front, and side, respectively. The platform is equipped with an Orange Pi AIpro 20T and a rigidly mounted front-facing RGB camera.}
\label{fig:embedded_platform}
\end{figure}

To evaluate the method beyond offline benchmark images, we deploy the trained depth networks on the mobile robotic platform shown in Fig.~\ref{fig:embedded_platform}. The figure presents the top, front, and side views of the vehicle, including the position of the front-facing RGB camera. The camera is rigidly mounted, and the Orange Pi AIpro 20T performs onboard depth inference. No additional ranging sensor is used as an input to the depth network.

Two multi-obstacle tracks are constructed on the same flat road surface, one under daytime illumination and the other at night. The road layout and camera mounting pose are kept unchanged, while the obstacles are placed at the prescribed positions along the test route. The vehicle suspension is retained during the experiments; consequently, the camera height and orientation are assumed approximately constant, but suspension motion can violate this assumption and was not quantified in the reported experiment. This setup is intended to examine whether a monocular depth model can provide a sufficiently stable distance cue for obstacle avoidance on a resource-constrained edge platform, rather than to replace a safety-certified ranging system.

\begin{figure}[!htbp]
\centering
\includegraphics[width=\linewidth]{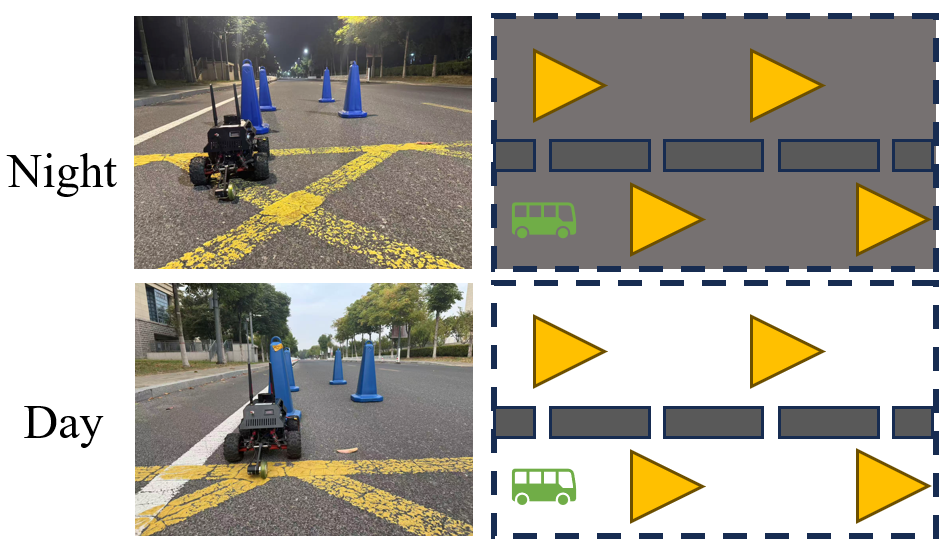}
\caption{Daytime and nighttime test tracks used in the embedded experiments. The schematic diagrams show the obstacle layouts and vehicle trajectories, while the corresponding photographs show the actual tracks under daytime and nighttime illumination.}
\label{fig:embedded_tracks}
\end{figure}

Fig.~\ref{fig:embedded_tracks} shows the layout and the corresponding real-world view of each test track. The daytime and nighttime experiments are conducted on the same road section with the same camera configuration. The nighttime track introduces weaker ambient illumination and stronger local contrast from artificial light sources, while the daytime track provides the corresponding standard-illumination condition.

For a fair comparison, UMT-DD, md4all, Lite-Mono, and PEMA are executed using the same input resolution, image pre-processing, obstacle detector, control logic, and avoidance threshold. In each trial, the vehicle is commanded to perform obstacle avoidance when the estimated distance to the currently selected obstacle becomes no larger than $0.5\,\mathrm{m}$. The trigger time, the predicted distance, and an independently measured reference distance are recorded. The same obstacle sequence is used for all methods. For each method, the daytime track and the nighttime track are each repeated 20 times, giving 40 trials in total.

\begin{figure}[!htbp]
\centering
\includegraphics[width=\linewidth]{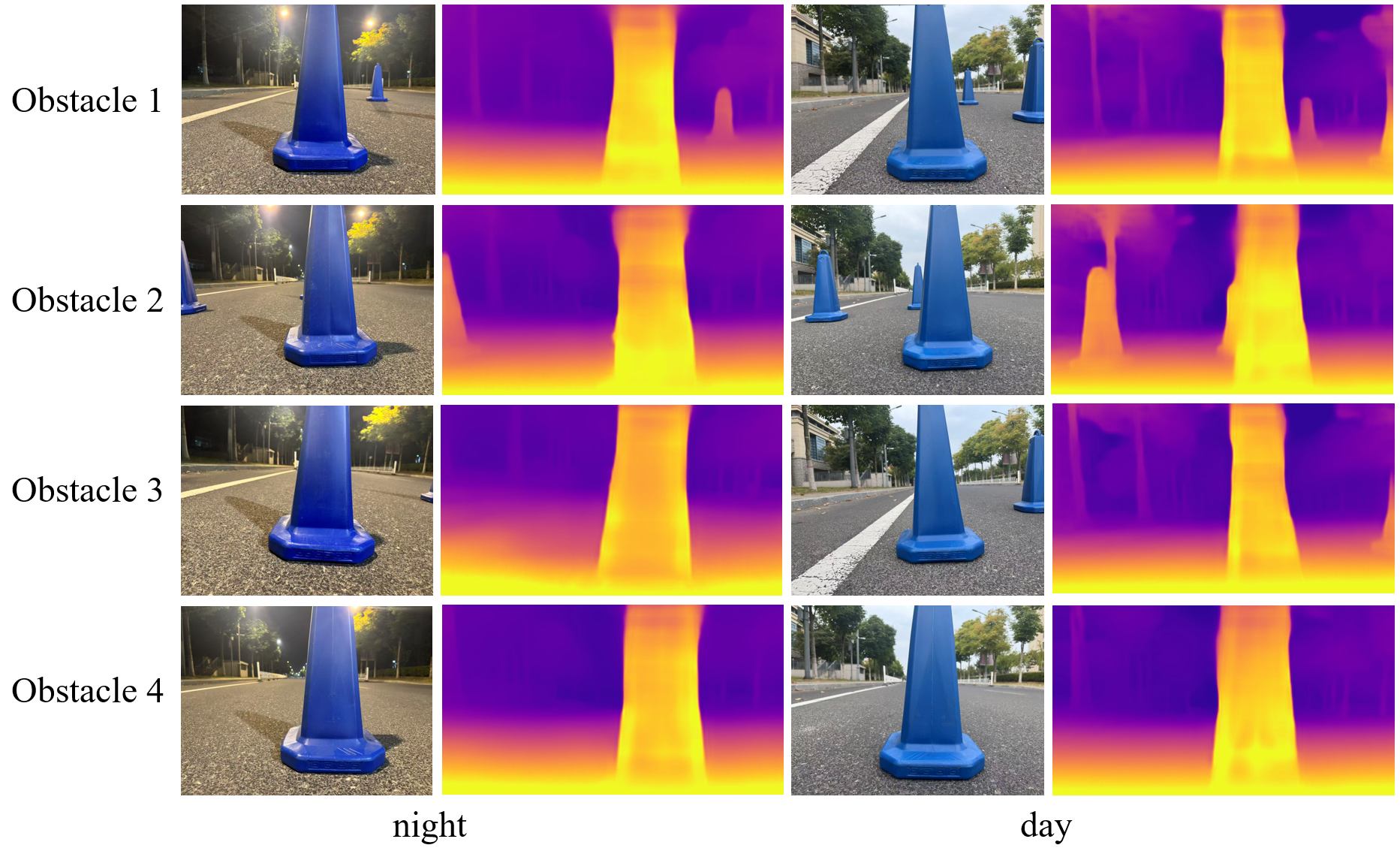}
\caption{Representative RGB images and UMT-DD depth predictions recorded in front of the four obstacles during the embedded experiments. Each RGB image is captured when the estimated obstacle distance reaches the $0.5\,\mathrm{m}$ avoidance threshold and is shown with its corresponding predicted depth map. The examples include both daytime and nighttime trials.}
\label{fig:embedded_obstacle_results}
\end{figure}

Fig.~\ref{fig:embedded_obstacle_results} presents the observations recorded in front of the four obstacles during the actual test runs. For each obstacle, the RGB image and the corresponding UMT-DD depth map are shown at the instant when the estimated distance reaches the $0.5\,\mathrm{m}$ threshold. The predicted depth maps retain the main obstacle and road structures in both lighting conditions. In the nighttime examples, the model continues to separate the obstacles from the surrounding scene despite weaker texture and stronger local illumination changes. These examples show the depth information used by the controller at the triggering instant; the true trigger distances are evaluated quantitatively below.

The main statistic is the mean true camera-to-obstacle distance at the instant when the avoidance command is issued. For method $m$ and lighting condition $c\in\{\mathrm{day},\mathrm{night}\}$, the mean trigger distance is computed as
\begin{equation}
\bar{D}_{m,c}
=
\frac{1}{20}
\sum_{n=1}^{20}D^{\mathrm{gt}}_{m,c,n},
\end{equation}
where $D^{\mathrm{gt}}_{m,c,n}$ denotes the independently measured true distance at the trigger instant in the $n$-th trial under condition $c$. We also report the overall mean absolute trigger-distance error relative to the $0.5$-m threshold across the 40 trials:
\begin{equation}
E_m
=
\frac{1}{40}
\sum_{c\in\{\mathrm{day},\mathrm{night}\}}
\sum_{n=1}^{20}
\left|D^{\mathrm{gt}}_{m,c,n}-0.5\right|.
\end{equation}

\subsubsection{Scale Alignment for Relative Depth}

The deployed UMT-DD model predicts a scale-ambiguous inverse-depth map rather than a depth map with an intrinsic metric scale. Let $s_m(p)>0$ denote the predicted relative inverse depth at image pixel $p$ for method $m$. A fixed reference region $\Omega_g$ is selected in the visible road area near the lower image boundary. Its camera-coordinate depth $Z_g$ is measured once after the camera is mounted. Because the camera is rigidly attached to the vehicle and all trials are performed on the same approximately planar road, $Z_g$ is treated as constant across trials. To reduce pixel-level noise, the reference value is computed as the median over a small valid region:
\begin{equation}
s_{m,g}
=
\operatorname{median}_{p\in\Omega_g}s_m(p).
\end{equation}
The reference road depth is fixed, but $s_{m,g}$ is re-estimated from each image. Thus the alignment uses a fixed geometric reference with an image-dependent output scale factor. The aligned camera-coordinate depth at an obstacle pixel $p_o$ is then obtained by
\begin{equation}
\hat{Z}_m(p_o)
=
Z_g\frac{s_{m,g}}{s_m(p_o)}.
\label{eq:embedded_scale_alignment}
\end{equation}
Equation~\eqref{eq:embedded_scale_alignment} assumes that the network output is inverse-depth-like, i.e., $s_m(p)\propto1/Z_m(p)$. If an implementation returns a depth-like quantity instead, its reciprocal is used before applying the same alignment. The distance used by the avoidance controller must be defined consistently with this quantity. In particular, if the controller requires Euclidean distance or longitudinal ground distance rather than optical-axis depth, the corresponding camera intrinsics and mounting pose are used to convert $\hat{Z}_m(p_o)$ into that distance before thresholding.

The obstacle location is not inferred from the depth map itself, since a depth map does not contain semantic labels. We first apply the same YOLO detector to the RGB image and obtain a bounding box
\[
b=(u_{\min},v_{\min},u_{\max},v_{\max})
\]
for each obstacle. Unless an instance mask is available, the bottom-center contact point
\begin{equation}
p_o=
\left(
\frac{u_{\min}+u_{\max}}{2},
v_{\max}
\right)
\end{equation}
is used to sample the depth map; a small neighborhood around $p_o$ can be aggregated by its median to improve robustness. The detector, confidence threshold, obstacle-selection rule, and depth sampling rule are held fixed across all compared methods. This controls the detector configuration across methods. It does not remove localization errors, model-dependent trigger timing, or the interaction between depth sampling, motion, and control delay.

\begin{table*}[!htbp]
\centering
\caption{Embedded distance-triggering evaluation on the daytime and nighttime tracks. Day and Night report the mean true distance at which the avoidance command is issued, based on 20 trials per condition and method.}
\label{tab:embedded_validation}
\fontsize{8}{9.5}\selectfont
\setlength{\tabcolsep}{2.5pt}
\begin{adjustbox}{max width=\textwidth}
\begin{tabular}{lccc}
\hline
Method & Day (m) & Night (m) & $E$ (m) \\
\hline
UMT-DD & 0.489 & 0.476 & 0.032 \\
md4all & 0.481 & 0.451 & 0.051 \\
Lite-Mono & 0.469 & 0.421 & 0.087 \\
PEMA & 0.485 & 0.459 & 0.046 \\
\hline
\end{tabular}
\end{adjustbox}
\par\smallskip\begin{minipage}{\linewidth}\fontsize{8}{9.5}\selectfont $E$ is the mean absolute error between the true trigger distance and the $0.5$-m threshold over all 40 daytime and nighttime trials.\end{minipage}
\end{table*}

As reported in Table~\ref{tab:embedded_validation}, UMT-DD has mean true trigger distances of 0.489 m by day and 0.476 m at night, and an overall absolute trigger-distance error of 0.032 m across 40 trials. These are measurements of the calibrated perception--control pipeline at one threshold. They are not continuous distance-estimation errors over an operating range, and the absolute error cannot be reconstructed from the two condition means alone.

Let $e_n=D^{\mathrm{gt}}_n-0.5$ m. Negative $e_n$ denotes a trigger after the vehicle has crossed the desired threshold; positive $e_n$ denotes an earlier trigger. The UMT-DD condition means imply mean signed offsets of $-0.011$ m by day and $-0.024$ m at night. They do not determine the maximum late-trigger error, the 95th percentile, or the number of missed triggers. These tail statistics are not available from the aggregate means, so the trigger evaluation is restricted to the reported mean distances and absolute errors.

Road-based alignment also provides a strong geometric prior. An analytical geometry-only reference can be derived from flat-ground ranging at the same detected contact point. If the camera center is at height $h$ above a plane with unit normal $n$, and the camera ray is $r=K^{-1}\bar p_o$, the ray-plane intersection is
\begin{equation}
X_o=\frac{h}{n^\top r}\,r,
\end{equation}
with the normal sign chosen so that the forward intersection is positive. This analytical reference depends on camera calibration, mounting pose, and contact-point localization. Since it is not evaluated experimentally here, the learned depth contribution cannot be separated from the planar-road prior in the current trigger measurements.

The scale-alignment sensitivity can be seen from $\hat Z=Z_gs_g/s_o$. A first-order propagation for $x=(Z_g,s_g,s_o)$ is
\begin{equation}
u_Z^2\simeq J\Sigma_xJ^\top,\quad
J=
\left[
\frac{s_g}{s_o},
\frac{Z_g}{s_o},
-\frac{Z_gs_g}{s_o^2}
\right].
\end{equation}
This expression preserves covariance between the two network samples, which share an image and a model. It covers only the alignment inputs. Contact-point localization, calibration and pose, and trigger synchronization add further contributions. At speed $v$, a time offset $\Delta t$ contributes an approximate distance offset $v\Delta t$. No combined numerical uncertainty is claimed without those measurements.

The current demonstration is limited to one camera mounting, approximately planar ground, two lighting conditions, and a 0.5-m threshold. Broader evidence requires multiple distance bins or thresholds, independently measured reference distances, pose and height perturbations, nonplanar or sloped ground, and a geometry-only baseline. The vehicular relevance of the depth benchmarks is clear, while the robot experiment supports only a local embedded feasibility claim. Vehicle-range obstacle sensing and braking decisions require separate validation.

\subsection{Failure Cases}

\begin{figure}[!htbp]
\centering
\includegraphics[width=\linewidth]{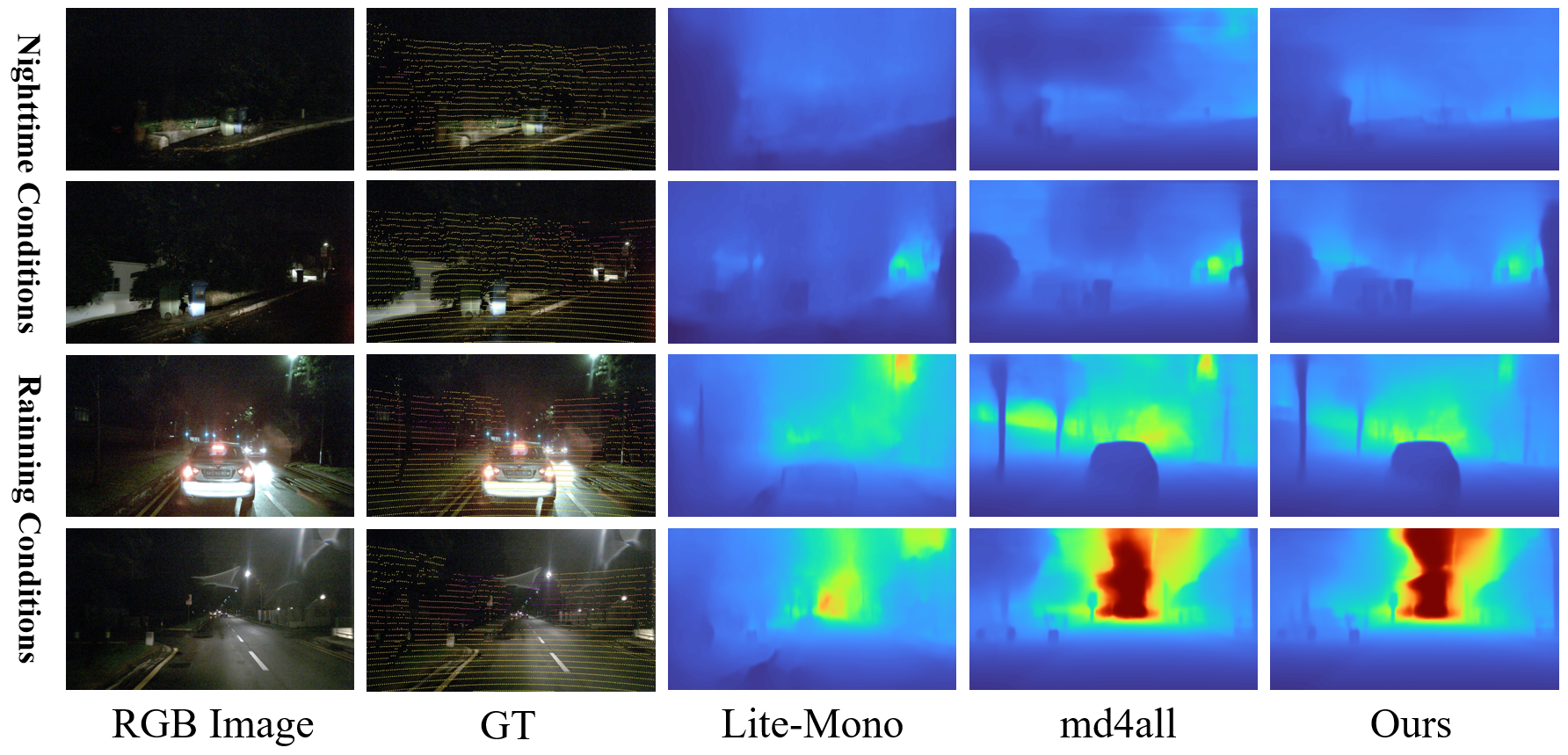}
\caption{Representative failure cases of UMT-DD on nuScenes nighttime scenes. Extremely weak far-range texture, severe glare, dense reflections, and complex dynamic traffic can still lead to ambiguous sky--scene boundaries or inaccurate local depth discontinuities.}
\label{fig:failure_cases}
\end{figure}

Although UMT-DD improves many nighttime predictions, it still has clear limitations under extreme degradation. As shown in Fig.~\ref{fig:failure_cases}, the model can fail when the far-range scene boundary is almost invisible or when strong glare occupies a large image region. In these cases, the distinction between distant structures and the sky may again become ambiguous, and some exposure-related artifacts remain.

\begin{figure}[!htbp]
\centering
\includegraphics[width=\linewidth]{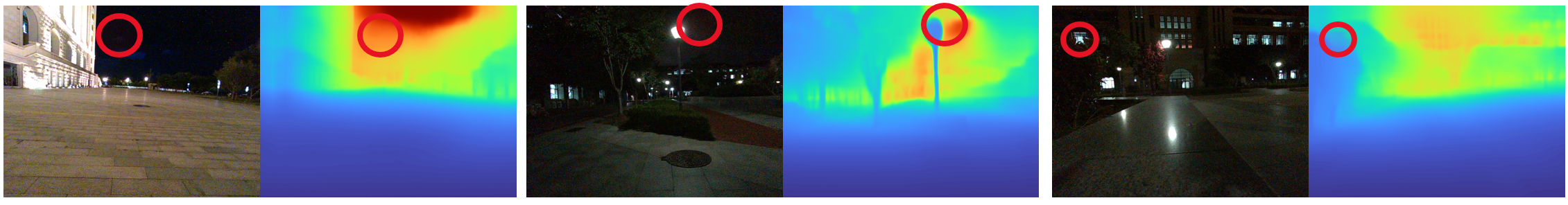}
\caption{Representative failure cases observed in real nighttime scenes. Severe underexposure, strong local glare, reflective surfaces, and weak object boundaries can produce incomplete scene structure or inaccurate local depth discontinuities.}
\label{fig:real_failure_cases}
\end{figure}

Similar failure modes are observed in the real-scene tests. As shown in Fig.~\ref{fig:real_failure_cases}, UMT-DD may lose fine structures in severely underexposed regions and produce unstable depth near strong light sources or reflective surfaces. Object boundaries can also become inaccurate when the foreground and background have similar appearance or when only limited texture is visible. These errors are more noticeable in the predicted depth maps than in ordinary nighttime cases because little reliable geometric evidence remains in the input image.

The failures in Figs.~\ref{fig:failure_cases} and \ref{fig:real_failure_cases} indicate that the proposed reliability filtering cannot fully recover geometry when all available cues are degraded. Teacher agreement may itself become unreliable in these regions, while neighboring frames can provide little additional information when illumination changes rapidly or correspondence is weak. The current model is therefore better suited to improving depth estimation under common nighttime degradation than to handling scenes in which most geometric evidence is lost. For safety-critical deployment, its predictions should still be combined with additional sensing or uncertainty-aware decision rules.

\section{Conclusion}

We presented UMT-DD, a nighttime monocular depth framework that combines heterogeneous-teacher supervision selection, shallow illumination adaptation, and training-time reference constraints. The teacher-routing strategy selects the type of supervision using confidence proxies, validity, and disagreement. RIGA adapts illumination-differencing ideas to the early encoder stages, while the motion/structure adaptation and daytime depth prior supply additional training constraints. The deployed model retains a compact single-frame inference path.

UMT-DD achieves 0.1884 Night AbsRel compared with 0.1921 for md4all, with 14.431M active parameters. V100 FP32 inference takes 9.56 ms versus 5.45 ms for md4all, reflecting an accuracy--runtime trade-off. The common-protocol comparisons with the 2026 methods DIDAF-Depth and IAIE\_LDE further show lower relative error and higher threshold accuracy with a smaller inference footprint, while IAIE\_LDE has lower nighttime RMSE. The RobotCar evaluation and real-camera examples characterize behavior under changes in camera and scene distribution. The embedded experiment yields a 0.032-m mean absolute trigger-distance error at a 0.5-m threshold with road-reference scale alignment.

The results describe the complete training framework and a controlled local distance-triggering pipeline. Teacher agreement remains a heuristic cue, the progressive configurations do not fully separate component effects from training budget, and single-seed results do not characterize training variability. Future work will examine matched supervision controls, independent reliability assessment, more efficient adapter execution, and broader distance and calibration conditions.

\backmatter
\bibliography{references}
\end{document}